\documentclass[10pt,fleqn]{article}

\usepackage[a4paper,margin=1in]{geometry}
\usepackage[utf8]{inputenc}
\usepackage[T1]{fontenc}
\usepackage{lmodern}
\usepackage{amsmath,amssymb}
\usepackage{graphicx}
\usepackage{booktabs}
\usepackage{longtable}
\usepackage{array}
\newcolumntype{L}[1]{>{\raggedright\arraybackslash}p{#1}}
\usepackage{siunitx}
\usepackage[round,authoryear]{natbib}
\usepackage{hyperref}

\usepackage{xcolor}
\usepackage{enumitem}
\usepackage{algorithm}
\usepackage{algpseudocode}
\usepackage[section]{placeins}

\hypersetup{
  colorlinks=true,
  linkcolor=blue!50!black,
  citecolor=blue!50!black,
  urlcolor=blue!50!black,
  pdftitle={Sapience: A Hybrid Architecture for Long-Context Reasoning and Continual Learning},
  pdfauthor={Oliver Zahn, on behalf of the Sapience Labs team}
}

\makeatletter\renewcommand\paragraph{\@startsection{paragraph}{4}{\z@}{0.4ex \@plus 0.2ex}{-1em}{\normalfont\normalsize\bfseries}}\makeatother

\newif\ifshowdecisions\showdecisionsfalse %
\newcommand{\decisionnote}[1]{\ifshowdecisions\marginpar{\raggedright\scriptsize\color{red!70!black}[decision #1]}\fi}

\newcommand{\ruled}[2]{\ifshowdecisions\textcolor{blue!60!black}{#2}\marginpar{\raggedright\scriptsize\color{blue!60!black}[ruled #1, 10-19]}\else #2\fi}
\newcommand{\ko}{KO}
\newcommand{\anr}{AnR}
\newcommand{\Lone}{L1}
\newcommand{\Ltwo}{L2}
\newcommand{\Ltwoa}{L2a}
\newcommand{\Ltwob}{L2b}
\newcommand{\Lthree}{L3}
\newcommand{\ab}{\discretionary{}{}{}}

\newcommand{\beamsixtynote}{the $n=36$ populated-gold set contains all 12 BEAM-10M calibration-holdout questions, so these cells are a within-set comparison, not held-in accuracy; see the errata list in Supplementary Section~\ref{app:r-errata}}

\title{\bfseries Sapience: A Hybrid Architecture for Long-Context Reasoning and Continual Learning}

\author{{\large Sapience Labs}\\[0.4em] {\normalsize Oliver Zahn, on behalf of the Sapience Labs team\thanks{Correspondence: \texttt{lvrzhn@gmail.com}. Contributor roles and disclosures: Section~\ref{s:authorship}. Aspects of the system described are the subject of pending patent applications.}}}

\date{December 2026\thanks{This paper is the body of the complete record (v5.0.1; Zenodo concept DOI 10.5281/zenodo.21894568), which is included with this submission as supplementary material (ancillary file \nolinkurl{anc/sapience-architecture-v5.0.1-complete-record.pdf}). References to Supplementary Sections A1 to A8 and Supplementary Tables 27 and 34 point into that record and keep its numbering. An earlier version of this work was released on Zenodo on 11 August 2026 (doi:10.5281/zenodo.21894569).}}

\begin{document}
\maketitle

\begin{abstract}
Frontier models accommodate long inputs by widening the context window. With a current frontier reader (Claude Opus 5.5), Sapience answers a 3-hop reasoning benchmark as accurately at a billion tokens of history as at four thousand: 29 of 30 questions at every length from 4K to 100M tokens and 96.7\% at 1B (three draws of the same 100 items). On the same 30 items the model on its own scores 50.0\% with the 1M history trimmed to about 940K tokens to fit its window, and 43.3\% at 2M with the history cut to fit. Sapience places a replaceable transformer reader beside a persistent, versioned store. The store retains what the system has read, records which facts newer ones have replaced, selects the few facts each question requires (a median of about 800 tokens here), and supplies the material for later weight updates. Complementary learning systems (CLS) theory predicts that a transformer alone is incomplete: like a neocortex without a hippocampus, one substrate cannot serve both fast episodic recall and slow generalization. The theory serves as an analogy from which testable predictions are derived, with no claim of anatomical correspondence. In this design the architecture carries the long-context selection and scaling load, while the reader sets much of the absolute accuracy level. With a Claude Sonnet 4.6 reader held fixed on the same task at about one million tokens, about 700 tokens from the store in place of a raw window of about 959K tokens raised accuracy from 34.4\% to 66.7\%. Most of that gain comes from the store's fact extraction at ingest rather than from its choice among the extracted facts. Given every extracted fact, the same reader scored 67.8\% (one draw), and plain BM25 and dense retrieval over the same facts scored 60.0\% (three reader draws), a difference from the store that is not significant. An earlier series with a Sonnet 4.5 reader holds about 82\% from 2M to 1B tokens (3 seeds at 2M to 10M, $n=100$ items per scale per seed). The Opus 5.5 points are descriptive, with 30 items per point below 1B, and for 26 of the 30 items the store hands the reader the same input at every length from 4K to 100M, so those points are not independent tests. Histories above 1M tokens are our extension of BABILong qa3, and the store's extractor is adapted to this task's events, so the result speaks for this task family. Because the store records which value replaced which, answering from it on real Wikipedia revision histories outperforms naive relevance retrieval by +40.4pp. In an internally pre-registered matched-acquisition design, replay from the store (the phase-1 training rows, replayed verbatim) reduces forgetting in two-phase LoRA adaptation of $\le$8B models by 47.0pp without impairing new-domain acquisition (+6.7pp point estimate; 97.5\% one-sided lower bound +0.3pp paired, $-0.2$pp independent; post-hoc 5pp non-inferiority margin). Generic replay, however, also retains stale values (14 of 81 superseded probes). Replay drawn only from the facts the store marks current reduced that count to 0 of 81, which a volume-matched control that dropped other rows did not (13.6\%). Inside the window, on 11 retrieval-class tasks of RULER 128K, the store's selection ties full-context reading with one matched reader and leads on the full response with a second, Kimi K2.6 (+3.9 points, 95\% CI [+1.6, +6.2]). The architecture also predicts where memory should not help or should remain off, and measurement confirmed both predictions: the in-window tie, and a lesion study in which enabling all six brain-inspired memory features for every query costs up to 47.2pp of P@1, while per-query conditional routing gains 13 to 31pp by category.
\end{abstract}

\section{Introduction}
\label{s:intro}

Frontier laboratories now ship million-token context windows, yet on \ruled{W11}{every model we benchmarked} the measured effective context fell well short of the advertised figure. A longer window, moreover, does nothing for what a model acquires within a session, which is lost when the session ends. In the sequential settings tested here, training new knowledge into the weights also erases much of the previously acquired knowledge.

In Sapience, a standard transformer occupies one replaceable slot and composes answers. A structured store beside it, with its own state and its own learning rules, determines what the model is shown and what it should later learn. This division of labour is taken from complementary learning systems (CLS) theory \citep{mcclelland1995cls,kumaran2016cls}, in which a fast episodic store and a slow learner are coupled by replay. The theory predicts that a transformer alone is architecturally incomplete, because a single substrate cannot serve both fast episodic recall and slow generalization. We use the analogy to generate testable predictions and make no claim of anatomical correspondence.

The predictions follow from a decomposition of long-context reasoning into two stages. \emph{Selection} places the right facts, in the right form and order, before the reasoner. In Sapience it comprises two steps, the extraction of typed facts when text is ingested and the choice among them when a question arrives. \emph{Composition} is the inference over those facts once they have been assembled. Because a strong reader already composes well, it sets the accuracy level. Selection is the stage that fails as the input grows, so a system that selects outside the model should maintain its accuracy far beyond the window. Inside the window, where every fact is already in view, a strong reader should tie the system that selects outside the model.

A second prediction concerns facts that change over time. A relevance search returns every version of a changed fact without indicating which is current, and a model that rehearses previously acquired knowledge rehearses stale values along with it. Sapience therefore maintains a single versioned state, the set of facts not yet replaced by newer ones, and uses it in both settings. Retrieval is restricted to that set at answer time, and the replay corpus is drawn from it at learning time.

The first prediction held when the reader was held fixed. With Claude Sonnet 4.6 reading both arms of a 3-hop task at about one million tokens, about 700 tokens from the store yielded 66.7\% and the raw window of about 959K tokens yielded 34.4\%, on 90 paired questions. Given every extracted fact, the same reader scored 67.8\% (one draw). Plain BM25 and dense retrieval over the same extracted facts, at the same budget, scored 60.0\%, which is not significantly below the store (three reader draws). Most of the gain therefore comes from the store's fact extraction at ingest rather than from its selection among the extracted facts. On the same task with a Sonnet 4.5 reader, accuracy remains near 82\% as the stored history grows from 2M to 1B tokens, while the reader's input stays under 700 tokens. Inside the window, on 11 retrieval-class tasks of RULER 128K, the store's selection scores 95.8 against 93.9 for full-context reading with one matched reader, a tie (paired difference +2.0 [$-0.8$, +4.7]), and leads on the full response with a second.

The prediction concerning changing facts held both at answer time and at learning time. On real Wikipedia revision histories, answering from the current set outperforms naive relevance retrieval by +40.4pp; the baseline, by contrast, held both the stale and the current value in 72 of 72 dateless probes and could not tell which was current. At learning time, replay from the store (the phase-1 training rows, replayed verbatim) reduced forgetting by 47.0pp [39.7, 54.0] in two-phase LoRA adaptation, with acquisition of the new domain non-inferior, and two replay-off controls attribute the effect to the replayed content. The content of the replay set matters as well. Generic replay protected stale values along with current ones, and 14 of 81 superseded probes returned the old value. Replay drawn only from the facts the store marks current reduced that count to 0 of 81, whereas a volume-matched control that removed an equal number of other rows left the rate at 13.6\%. A write-time aggregation gate adds one consolidation function with a measured boundary. On the groups its index covers, it asserts the right distinct count on 70 of 72 probes, against 24 of 72 for a compute-matched LLM counter (Section~\ref{sec:architecture}).

The design also specifies where the store should not help or should remain off. One such case is the in-window tie. The other is a lesion study, in which enabling all six brain-inspired memory features for every query costs up to 47.2pp of P@1, whereas per-query conditional routing gains 13 to 31pp by category. Routing is therefore a leverage point, although the shipped router is disabled in the headline configuration.

The paper contributes the architecture, stated as three operations over one versioned store (Section~\ref{sec:architecture}); matched-reader measurements of selection at a million tokens, past the window and inside it (Section~\ref{s:selection}); measurements of the same versioned state at answer time and at learning time, including replay restricted to current facts (Sections~\ref{s:currency} to~\ref{s:current-learning}); and the record of nulls that bounds where the architecture helps (Sections~\ref{sec:ablations} and~\ref{s:limits}). Table~\ref{b:tab:claim-map} lists the four claims.

Section~\ref{sec:methodology} gives the measurement protocol, Section~\ref{s:other} summarizes the other measured results, Section~\ref{sec:discussion} discusses mechanism and cost, and Section~\ref{s:related} places the design among related systems. Each result is reported with the caveat that governs it and a pointer to its full record. The supplementary material, included with this submission as an ancillary file, carries the full record with every negative result, and references to Supplementary Sections and Tables point into it.

\begin{table}[tb]
\centering
\footnotesize
\caption{The four claims, one row each, with the architecture layer that carries them. Every row is expanded, caveated and provenance-tracked in Supplementary Table~\ref{tab:evidence-map} and the section cited.}
\label{b:tab:claim-map}
\renewcommand{\arraystretch}{1.15}
\begin{tabular}{p{3.2cm}p{8.4cm}p{2.9cm}}
\toprule
Function & Principal result & Architecture layer \\
\midrule
Long-context selection & 66.7\% vs 34.4\% at 1M tokens, identical reader ($n=90$ item-paired), mostly from fact extraction at ingest (\S\ref{s:matched}, Table~\ref{tab:e1-flatrag}, Supplementary Section~\ref{sec:matched-reader-qa3}) & \Lone{} + cortex \\
Current truth & +40.4pp over naive relevance-RAG on real Wikipedia revision histories (\S\ref{s:currency}, Supplementary Section~\ref{sec:wiki-realism}); current-only replay 0/81 stale responses (volume-matched control does not reproduce it: 13.6\% tax; \S\ref{s:current-learning}, Supplementary Section~\ref{sec:l3-conflict}) & \Lone{} $\to$ \Lthree{} \\
Cross-episode aggregation & Write-time distinct-count materialization: +22.8pp over a compute-matched LLM counter on covered groups (trend $-3.3$pp); single-episode exactly neutral (\S\ref{sec:architecture}) & \Ltwo{}, subclaim \Ltwoa{} \\
Durable adaptation & 47--75pp less forgetting at matched-or-better acquisition (post-hoc non-inferiority, 2/3 instruments), plus a qualified 72B extension (\S\ref{s:learning}; Supplementary Section~\ref{sec:l3-results}, Supplementary Section~\ref{sec:l3-ladder}) & \Lthree{} \\
\bottomrule
\end{tabular}
\end{table}

\section{Architecture}
\label{sec:architecture}

\subsection{Overview}

Sapience is a hybrid architecture for long-context reasoning. A frontier model on its own is a pure-transformer, cortex-only architecture, which scales the attention substrate, extends the window and assumes that long-context reasoning emerges. CLS theory \citep{mcclelland1995cls,kumaran2016cls} predicts that this design point is architecturally incomplete. Brains evolved a small hippocampus and a slow neocortical replay process specifically because a single substrate cannot serve both fast episodic recall and slow generalization. Sapience instantiates that separation in digital form.

The system has five components arranged around a per-query routing layer: \textbf{\Lone{}}, the hippocampus (a structured store of knowledge objects, \ko s, with hybrid lexical, dense and edge-propagation retrieval: fast, episodic, low-cost, high-capacity); \textbf{\Ltwo{}}, cortical replay (a consolidation pass that clusters episodic \ko s across domain boundaries, synthesizes higher-order claims and writes them into a separate semantic tier); \textbf{\Lthree{}}, sleep-stage adaptation (selective weight or policy adaptation tied to attribution-tagged data); the \textbf{Sapience router} (per-query path selection, the prefrontal / basal-ganglia analog); and the \textbf{cortex slot} (a substitutable transformer reader that composes the final answer over the retrieved state). An optional A1 verifier gates the cortex output and allows abstention. In the dataflow, a query enters the router, which selects a path across \Lone{}, \Ltwo{}, \Lthree{} and reader. The optional verifier gates the reader's output before the final answer leaves the system.

Two design properties matter for the rest of the paper. One is \textbf{cortex substitutability}. Sapience with a Sonnet 4.6 reader and Sapience with a Qwen-3.5-122B reader (written Sap+Sonnet 4.6 and Sap+Qwen-3.5-122B below) reach the same 44.4\% point estimate on BEAM-60 $n=36$ (single run each; preliminary; the caveats are stated once, in Section~\ref{sec:reader-swap}); the design intent is that the architecture, not the choice among frontier-tier cortices, carries the long-context reasoning load. The measured boundary so far: frontier-tier readers coincide on BEAM-60, while an 8B reader running the same retrieval sits 20.2--30.3pp below a frontier reader on the MuSiQue ladder (Supplementary Section~\ref{app:intro-extended}); the architecture carries the beyond-window advantage, the cortex much of the absolute accuracy. The other is that \textbf{the routing decision surface is high-leverage}. A router-removal lesion moved +17.78pp on LongMemEval-S held-in $n=180$ (McNemar $p=1.86\times10^{-7}$), evidence that routing is one of the leverage points in the system, not that the shipped router lifts the headline; it is disabled in the headline configuration (full treatment in the brain-router subsection below and Supplementary Section~\ref{app:arch-detail}).

\subsection{The operations, precisely}
\label{sec:operations}

The components above reduce to three operations over one data structure. The store $S$ is a set of typed units $k = (s, r, v, \rho, \tau)$ (subject, relation, value, provenance, write time) with a directed edge set $E$ whose types include \textsc{supersedes}. The definition the rest of the paper relies on is
\begin{equation}
\mathrm{current}(S) \;=\; \{\, k \in S \;:\; \mathrm{invalid}(k) = \varnothing \;\wedge\; k \notin \mathrm{targets}(E_{\mathrm{sup}}) \,\},
\label{eq:current}
\end{equation}
the set of units not invalidated and not the target of any supersession edge. Every currency result in this paper is a consequence of operating on $\mathrm{current}(S)$ where baselines operate on $S$.

\begin{algorithm}[tb]
\caption{\textsc{Write}$(x)$: ingest one observation}
\begin{algorithmic}[1]
\For{each typed fact $f=(s,r,v)$ extracted from $x$}
  \If{$\mathrm{admission}(f) < \theta_a$} \textbf{continue} \Comment{write gate: most of $x$ is discarded}
  \EndIf
  \State $k' \leftarrow (s,r,v,\rho(x),\mathrm{now})$ \Comment{the new unit}
  \If{$\exists\, k \in \mathrm{current}(S)$ with $\mathrm{key}(k)=(s,r)$ and $\mathrm{value}(k) \neq v$}
     \State add edge $k' \xrightarrow{\textsc{supersedes}} k$;\; $\mathrm{invalid}(k) \leftarrow \mathrm{now}$ \Comment{the old value stays, marked}
  \EndIf
  \State $S \leftarrow S \cup \{\,k'\,\}$
\EndFor
\State update materialized aggregates over $\mathrm{current}(S)$ \Comment{\Ltwo{} aggregation gate, write-time}
\end{algorithmic}
\end{algorithm}

\begin{algorithm}[tb]
\caption{\textsc{Retrieve}$(q, B)$: answer-time selection under budget $B$}
\begin{algorithmic}[1]
\State $C \leftarrow \mathrm{current}(S)$ \Comment{superseded values excluded here, before ranking; Eq.~\ref{eq:current}}
\State $C \leftarrow$ top-$K$ of $C$ by hybrid score (lexical + dense + edge signals) \Comment{$K \approx 20$}
\While{router selected the multi-hop path \textbf{and} new bridge entities appear in $C$}
   \State extract bridge entities from $C$;\; re-query;\; $C \leftarrow C \cup C_{\mathrm{new}}$ \Comment{iterative bridge-following}
\EndWhile
\State \Return $\mathrm{pack}(C, B)$ \Comment{$\leq B$ tokens to the reader; $B \approx 700$ on the qa3, BEAM and \Ltwo{} cells; other budgets stated where used}
\end{algorithmic}
\end{algorithm}

\begin{algorithm}[tb]
\caption{\textsc{Consolidate}$(S, D_{\mathrm{new}})$: replay-scheduled weight adaptation (\Lthree)}
\begin{algorithmic}[1]
\State $D_{\mathrm{rep}} \leftarrow$ training rows drawn from $\mathrm{current}(S)$ \Comment{in the experiments reported here, the phase-1 training rows replayed verbatim}
\State $k^{*} \leftarrow \min\{\, k : \mathrm{acq}(\mathrm{ft}(D_{\mathrm{new}} \oplus k \cdot D_{\mathrm{rep}})) \in \mathrm{WilsonBand}(\mathrm{acq}(\mathrm{ft}(D_{\mathrm{new}}))) \,\}$ \Comment{dose search}
\State $\theta' \leftarrow \mathrm{ft}\big(\theta;\; \mathrm{interleave}(D_{\mathrm{new}},\, k^{*} \cdot D_{\mathrm{rep}})\big)$ \Comment{confirmed at 3 seeds before adoption}
\end{algorithmic}
\end{algorithm}

Each of the headline results in this paper measures one line of these blocks. Line~1 of \textsc{Retrieve} is the +40.4pp Wikipedia currency result (a relevance-only baseline retrieves both values of a changed fact and cannot rank truth; restricting the candidates to $\mathrm{current}(S)$ can). The $\mathrm{pack}$ budget on line~6 is why the reader ingests ${\sim}700$ tokens whether the history is 4K or 10M. Line~1 of \textsc{Write}, the extraction of typed facts, carries most of the million-token gain of Section~\ref{s:matched}. The dose search $k^{*}$ in \textsc{Consolidate} (where $\mathrm{WilsonBand}$ denotes the 95\% Wilson interval around no-replay acquisition) is what makes every retention claim acquisition-matched rather than bought by under-training, and line~1's restriction to $\mathrm{current}(S)$ (versus replaying all of $S$) is itself the internally pre-registered supersession-aware ablation reported in Section~\ref{s:current-learning} (full record: Supplementary Section~\ref{sec:l3-conflict}). Because extraction quality at ingest strongly affects downstream accuracy (Sections~\ref{s:matched} and~\ref{s:currency}), task-specific versus general-purpose extractor configurations, admission scoring and hybrid fusion weights are described per cell in Sections~\ref{s:l1-body} and~\ref{s:selection} and Supplementary Section~\ref{app:l1-detail}.

\begin{figure}[tb]
\centering
\includegraphics[width=0.98\textwidth]{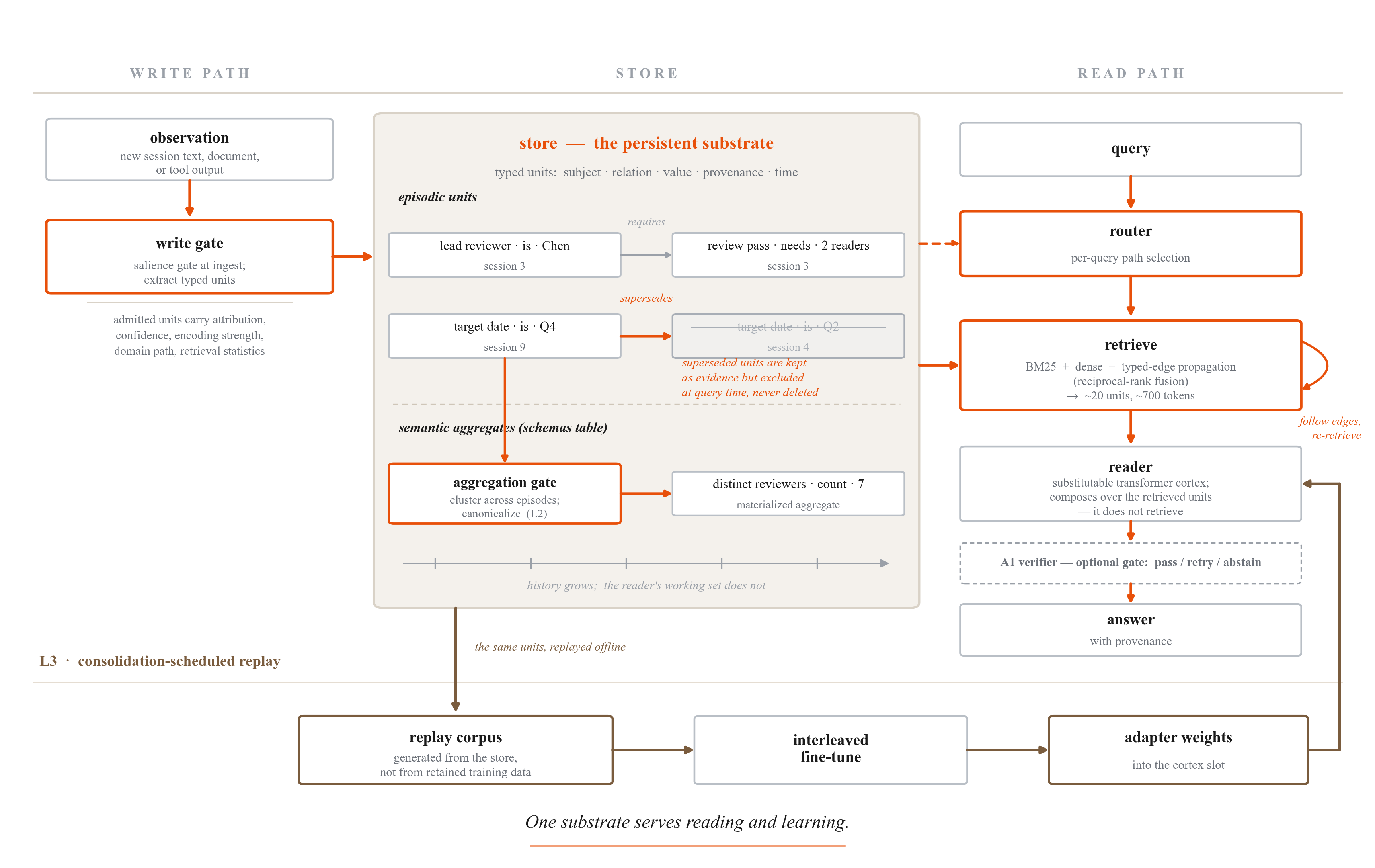}
\caption{The system as one data flow. Write path (left): observations pass the write gate and become typed units in the store; a key collision adds a \textsc{supersedes} edge; the old value is kept as evidence but leaves $\mathrm{current}(S)$ (Eq.~\ref{eq:current}). The aggregation gate (\Ltwo) materializes cross-episode aggregates at write time. Read path (right): the router selects a path, retrieval returns ${\sim}20$ current units (${\sim}700$ tokens) with iterative bridge-following for multi-hop queries, and the substitutable reader composes the answer. Bottom (\Lthree): the same units, rendered as a replay corpus, are interleaved into weight adaptation on a consolidation schedule. One substrate serves reading and learning.}
\label{fig:dataflow}
\end{figure}

\paragraph{What ``current'' means.} ``Current'' here denotes the store's recorded state. Whether the recorded state matches the answer sought depends on correct extraction, identity matching and update order. The predicate does not verify factual truth; it serves current-state questions. Questions about a value's full history are a measured weakness (Section~\ref{s:currency}).

\subsection{The life of a fact}
\label{sec:worked-example}

A concrete trace of the three operations uses a real fact class from the conflict corpus. In March, a session ingests a project's configuration discussion. The write gate discards the prose and admits one typed unit: (\texttt{server.max\_tokens}, \textsc{default-is}, \texttt{4096}), with provenance pointing at the source line and a write timestamp. In June, a query arrives: ``what's the default token cap?'' The router sees a single-fact lookup, retrieval scores candidates, the unit surfaces among ${\sim}20$ others, and the reader answers from a ${\sim}700$-token slice: \texttt{4096}. In July, the default changes. The new observation writes (\ldots, \texttt{256}); \textsc{Write} lines~5--6 find the key collision, add a \textsc{supersedes} edge, and mark the old unit invalid; \emph{the old value is retained, as evidence, but leaves} $\mathrm{current}(S)$. The same query now returns \texttt{256}, not because anything was deleted or re-embedded, but because \textsc{Retrieve} line~1 restricts its candidates to $\mathrm{current}(S)$; a similarity-only system retrieves both values and guesses. At the next consolidation trigger \textsc{Consolidate} renders training rows from $\mathrm{current}(S)$, so the replay corpus includes \texttt{256} and not \texttt{4096}, and the current value begins its migration into weights at a dose that provably does not crowd out new learning. We measure acquisition and retention after such training in Section~\ref{s:current-learning} (full record: Supplementary Section~\ref{sec:l3-conflict}).\decisionnote{W14}

\subsection{\Lone{}: hippocampal episodic retrieval}
\label{s:l1-body}

\Lone{} carries the current measurements and is the most mature layer: shipped and benchmarked across LongMemEval-S, BEAM-10M populated-gold, and matched-judge head-to-head against the published memory-system fleet. The preceding statement has one scope qualification. The salience write gate described below is part of the shipped \texttt{ko\_write} path, but the benchmark adapters used for the qa3 and Olympiad cells bypass it and write extracted units directly. This matches the \texttt{infer=False} convention used for the competitor arms so that extraction quality is not a confound. Ingest-time bounding in those cells is produced by the task extractor, not by the salience gate, and no cell in this paper benchmarks the gate itself; its isolating evidence is the salience-paper instrument named in the record (Supplementary Section~\ref{app:l1-detail}). The unit of storage is a Knowledge Object (\ko): a content payload with attribution identity, encoding strength, confidence, domain path, optional structural metadata, and per-\ko{} retrieval statistics, written through a salience gate at ingest and connected by typed edges (\texttt{supports}, \texttt{contradicts}, \texttt{supersedes}, \texttt{requires}, \texttt{derived\_from}); the supersession edge lets retrieval exclude superseded \ko s at query time without deleting them, preserving attribution and audit. Retrieval is hybrid (BM25, dense-embedding cosine, and typed-edge propagation combined by reciprocal-rank fusion), and the retrieval set is injected into the reader context as discrete \ko{} claims with provenance: the cortex composes over them; it does not retrieve. Inside \Lone{} sits a hippocampal feature stack of \emph{conditional accelerators}, not universal multipliers: a lesion study found that turning all six features on as universal multipliers costs up to 47.2pp of P@1, while per-query conditional routing gains +13 to +31pp by category, which is what motivates the router. The layer's plateau on BEAM-10M is not at the retrieval-set or rerank layer: six independent retrieval-side interventions failed to move it (Section~\ref{sec:ablations}), so the bottleneck is upstream at ingestion or downstream at reader composition. Schema, retrieval-channel, feature-stack, and current-production detail: Supplementary Sections~\ref{app:l1-detail} and~\ref{app:layer-detail}.

\subsection{\Ltwo{}: cortical replay / cross-domain consolidation}

\Ltwo{} is a cortical-style replay process over the \Lone{} episodic store, the digital analog of slow-wave and REM consolidation: the pipeline clusters episodic \ko s by semantic proximity across domain boundaries, an LLM consolidator synthesizes a higher-order claim per cluster, the claim is written into a separate \texttt{schemas} table with longer decay and provenance back to its source cluster, and the episodic encoding strength of the source members is reduced (mechanism detail: Supplementary Section~\ref{app:layer-detail}). The direct evidence is a held-out test of its write-time index on distinct-count aggregation: a gold-blind selectivity-plus-canonicalization gate recovers distinct-count aggregation on a held-out real corpus (OpenAlex-derived planted-spine construction) to \textbf{0.75} [Wilson 95\% 0.55, 0.88] against a FlatRAG control at \textbf{0.04} [0.01, 0.20], non-overlapping CIs, recovering about 75\% of a hand-matched extraction ceiling, so we do not call it parity. The boundary map has three measured exceptions (arxiv non-separating, cosmology an initial failure, one synthetic domain a regression), and a pre-registered adaptive-extraction-grain iteration closes the largest boundary at 12-seed power (cosmology 1/24 to \textbf{24/24} [0.86, 1.00], zero regressions). Full iteration history: Supplementary Section~\ref{app:l2-agg}.

A pre-registered \emph{system-level} functional test closes the gap between that index-level result and the architecture. With the aggregation gate wired into the full retrieval path at an identical 700-token evidence budget, identical reader, and identical router, L1-plus-gate beats L1-only on cross-episode questions (questions programmatically verified unanswerable from any single episode) by \textbf{+11.1pp} (item-cluster bootstrap 95\% CI [+2.2, +21.8]; pooled exact McNemar $p=0.0017$; 3/3 seeds positive), with the gain concentrated in distinct-count aggregation (+21.1pp [+4.6, +38.9]). On single-episode questions the two arms produce zero discordant answers ($|B-A|=0.0$pp, inside the pre-specified $\pm$5pp equivalence margin); specificity is exact, and the gate helps only where cross-episode abstraction is required. Four qualifications apply to that number. There is \emph{no measurable gain on the pre-declared trend generalization probe}, a low-power probe additionally confounded by a reader directional bias (the L1-only arm answered ``falling'' for essentially all trend items, so the ${\sim}0.52$--$0.54$ scores across arms reflect a biased binary guesser), so the trend result is a bounded non-finding rather than a measured boundary of the gate. The gold-summary oracle arm did not exceed the gate under the 7B reader, but its injection design is confounded and no recovery fraction is reported; it indicates only that the reader, not the gate's content, binds further gains. The test is a \emph{single reader at a single scale} (Qwen2.5-7B-4bit), which supports no transfer claim. And the instrument is \emph{synthetic}; real-corpus replication is future work. Scoring is deterministic, with no judge, and the cell was independently audited before use (Supplementary Section~\ref{app:provenance}).

A compute-matched control resolves what that contrast can be attributed to. Arm B carries a gold-blind write-time extractor and the \Lone{}-only arm carries none, so their difference conflates the aggregation gate with the presence of any write-time LLM pass over the corpus. A pre-registered extension added a counter arm that emits the byte-identical sentence over the same corpus at six seeds. Beyond a generic write-time LLM pass the pooled cross-episode contribution is \emph{not separable}: $+9.7$pp, template-clustered 95\% CI [$-1.2$, $+21.1$], a null under the pre-registered clustered rule. The mechanism is separable and localized. On the 72 of 180 probes whose target group the aggregate index covers, the gate beats the counter by \textbf{+22.8pp} [$+8.1$, $+38.2$] (6/6 seeds). On the 108 probes it does not cover the difference is exactly 0.00pp. The row-level account is sharper than the pooled delta. The gate asserts the correct count on 70 of 72 covered probes (97.2\%) against 24 of 72 (33.3\%) for the counter. \emph{Conditional} on the asserted count being correct the two arms are indistinguishable (88.6\% versus 87.5\%), because the reader copies the asserted count and never counts the enumeration itself. In all 48 wrong-count cases the counter's own deduplicated value list equals gold, so it identifies the right set and miscounts it. The same contrast runs $-3.3$pp [$-5.0$, $-1.7$] against the gate on trend questions, and the two subsets are always reported together. The extension establishes deterministic count correctness on covered groups, for this counter (one prompt, one model, temperature 0) on this instrument, and not a statement about LLM counting in general.

\Ltwo{} accordingly separates into two subclaims with different evidential standing. \textbf{\Ltwoa{} (materialized cross-episode aggregates)} is a measured system-level function with a mapped boundary: distinct-count aggregation over groups the write-time index covers is positive, trend questions are not, and single-episode controls are exactly neutral. \textbf{\Ltwob{} (semantic and schema consolidation)} covers higher-order semantic synthesis, trend abstraction, cross-domain schema transfer, multi-reader transfer, and downstream benchmark lift. \Ltwob{} is implemented and theoretically motivated, but its upstream evidence is budget-fragile and its broad transfer is unestablished; the paragraph below reports what it rests on today.

The design principle \Ltwo{} instantiates (consolidating synthetic augmentation generated from stored episodes into the weights adds value beyond simple rehearsal of those episodes) has one upstream training-time data point, in which the augmentation is generated \emph{per episode}: no cross-episode pairing operation exists in the curriculum, and the measured effect is independent of whether the episode pool is within- or cross-domain. DREAMS \citep{zahn2026dreams} lifts overall held-out accuracy by \textbf{+5.64pp} over training on raw episodes alone (seed SD 2.31, 95\% CI [2.77, 8.51]; matched, 5/5 seeds positive), but the effect is \emph{budget-fragile}: extended-training deltas are approximately null integrated over the iter 170--282 window, and the generalization-only slice ($+4.04$pp) only barely excludes zero, so it is a real-but-budget-fragile effect at a pre-registered checkpoint, not a robust headline. External transfer is unestablished: GSM8K is a documented null, MMLU-Pro small-directional and non-significant, and within Sapience the \Ltwo{}-versus-no-\Ltwo{} delta on LongMemEval-S is $-1.11$pp (NS, pooled $n=180$) with a 4-cell BEAM-10M sweep inside the baseline Wilson CI; a 2x2 multi-seed disambiguation (router $\times$ \Ltwo{}) is not yet reported. Full budget-fragility exposition and transfer forensics: Supplementary Section~\ref{app:dreams}. On present evidence the write-time index is measured-positive with mapped boundaries, the upstream primitive is budget-fragile, and benchmark transfer is null, with the wiring in active engineering. We do not propose removing \Ltwo{}: CLS theory says the cross-domain consolidation function is necessary at multi-day and multi-week horizons, which BEAM-10M may not exercise.

\subsection{\Lthree{}: sleep-stage adaptation}

\Lthree{} is the longest-horizon layer. Its biological analog is systems consolidation, the slow sleep-stage process by which hippocampal episodes are integrated into stable cortical and procedural representations over months. In an AI system the corresponding mechanism is selective weight or policy adaptation tied to attribution-tagged data (compare EVAF's test-retest protocol for selective parametric consolidation \citep{evaf2026}). The full V1/V2/R4 record is in Supplementary Section~\ref{app:l3}. \textbf{V1 (factual LoRA) does not transfer out of distribution}: its Llama-3.1-8B adapter (V7) scores 96--100\% in distribution but \textbf{16.7\%} on BEAM-10M ($n=36$), and its Llama-3.3-70B adapter (V8) \textbf{8.3\%}; the diagnosis is supervised LoRA overfitting to \ko-template structure, and more parameters do not fix it. \textbf{V2 (procedural policy learning) is designed, not yet validated}, its falsification bar being the +17.78pp router ceiling below at 3+ seeds, leakage-clean. \textbf{R4 (replay-curriculum consolidation) is a pre-registered weight-level null}: an admission-gated light-replay curriculum does not lift post-cutoff coding resolution over base weights (django, $n=30$, 0 of 9 filtered cells supporting H1), with an affirmative dose-response law. \textbf{The replay-interference line delivers the layer's first mechanism-verified positive}: consolidation-scheduled replay from the episodic store (the phase-1 training rows, replayed verbatim) cuts catastrophic forgetting at matched acquisition, with dose- and step-matched ablations isolating the replayed content as the mechanism. That is one of the paper's two principal results; design, generalization, ablations, real-corpus replication, conflict behaviour, and scope are in Section~\ref{s:learning} and, in full, Supplementary Section~\ref{sec:l3-results}.

\subsection{Sapience router}

The router is the orchestration layer: per-query path selection across \Lone{}, \Ltwo{}, \Lthree{}, the hippocampal feature stack, and the cortex slot. The current router is a hand-tuned classifier (regex patterns plus a small Haiku classifier head), and the procedural-\Lthree{} redesign targets this exact decision surface. A direct removal test on LongMemEval-S held-in $n=180$ (pooled multi-seed, fixed Sonnet judge) gives router-OFF versus a poorly-calibrated router-ON \textbf{+17.78pp, McNemar $p=1.86\times10^{-7}$}. Two readings are both correct (the on-configuration was miscalibrated, and the routing decision is one of the largest leverage points in the system), and both argue for procedural-\Lthree{}; the number is evidence that routing is high-leverage, not that the shipped router lifts the headline. Router off is the headline-baseline configuration that produces the locked LongMemEval-S cells.

\subsection{Cortex slot}

The cortex slot is the substitutable transformer reader; it composes a final answer from the state assembled by \Lone{} + \Ltwo{} + \Lthree{} + the router. Under cortex substitution on a matched protocol, Sap+Sonnet 4.6 and Sap+Qwen-3.5-122B (open-weight, on Mac Studio) both score 44.4\% on BEAM-60 $n=36$ (single run each; preliminary reader-swap robustness, with the caveats in Section~\ref{sec:reader-swap}). Llama-3.3-70B-4bit and DeepSeek-V3.2 are integrated; their full sweep is not yet reported. Because the cortex sees only the retrieved \ko s rather than the raw substrate, Sap+Sonnet at 10M-token scale runs more than 1000x cheaper per query than the same frontier model without Sapience (Section~\ref{sec:discussion}). Full text: Supplementary Section~\ref{app:arch-detail}.

\subsection{A1 verifier (optional gate)}

The A1 verifier is a post-reader verification step gated by a configuration flag that is off by default. It is the biological analog of the abstention-and-error-monitoring function ascribed to anterior cingulate cortex. After the cortex emits a candidate answer, the verifier (Sonnet 4.6, temp=0) re-reads it against the retrieved \ko s and returns pass, hint-and-retry, or abstain. On BEAM-10M held-in $n=24$, seed 1, it cuts the confident-wrong rate by 45.8pp (58.3\% to 12.5\%) at 0pp net accuracy (41.7\% in both arms; McNemar $p=1.0$ on this $n$; single seed, provisional). As an architectural component, A1 closes a structural gap that a frontier model on its own has no mechanism to address. Full treatment: Supplementary Section~\ref{sec:calibration}.

\section{Methodology}
\label{sec:methodology}

This section states, in summary, the benchmarks, splits, readers, judges, and seed protocol that produce the numbers in later sections, plus the six-component set of validation procedures that protects them (Table~\ref{tab:protocol}). Every choice is locked by a source-of-truth document and none depends on an in-flight run; the full protocol (per-benchmark descriptions, the reader/judge matrix, the seeded tie-breaking intervention, the deterministic-path amendment to the multi-seed rule, the BEAM-10M lost-runner provenance disclosure, the cost gates and independent audit protocol, and the Olympiad v3-Lite pre-registration) is stated in full in Supplementary Section~\ref{app:methodology-full}, with per-topic detail in Supplementary Sections~\ref{app:benchmarks}, \ref{app:q1}, \ref{app:cal}, \ref{app:skeptic}, \ref{app:prereg}, and~\ref{sec:beam-lost-runner}.

\begin{table}[tb]
\centering
\footnotesize
\caption{Measurement protocol in summary. Full statements, sources of truth, and the amendments they carry: Supplementary Section~\ref{app:methodology-full}.}
\label{tab:protocol}
\renewcommand{\arraystretch}{1.15}
\begin{tabular}{p{3.1cm}p{11.4cm}}
\toprule
Component & Locked setting \\
\midrule
Benchmarks & LongMemEval-S, BEAM-10M populated-gold, BABILong qa1--qa3 (frontier probe; at 1M the prompt is ${\sim}$1.33--1.36M Anthropic-tokens), MuSiQue (official normalized answer-EM, no judge), write-order and Wikipedia-revision temporal grids, Repo-Evolution; leakage-clean validity checks carrying no headline (MultiHopRAG, GRE, LongBench v2, RULER multi-hop) \\
Splits / leakage & Two pre-committed stratified holdouts, file-level enforced: LongMemEval-S 20\% ($n=101$ of 500; headline over held-in $n=399$); BEAM-10M one-third per seed ($n=12$ of 36, one-third because per-category $n$ is 6; headline over held-in $n=24$). \texttt{check\_calibration\_leakage.py} must exit 0 before any table, figure, or chart is locked \\
Readers & Primary closed Sonnet 4.6 (temp 0); primary open Qwen-3.5-122B-A10B-8bit; DeepSeek-V3.2, Llama-3.3-70B-4bit, Haiku-4.5 and Qwen2.5-7B/72B used where stated. In every matched comparison both arms use the identical reader \\
Judges & Primary Sonnet 4.6 temp 0 ($\kappa$ to Opus 0.900; Haiku excluded, having diverged ${\sim}$80pp on identical predictions). Headline cells re-judged by three non-Anthropic judges (GPT-5.5, GPT-5-mini, Qwen3-235B): $\kappa=1.0$ on the qa3 1M cell ($n=100$), the BEAM-10M headline arm ($n=72$) and the matched-reader pair ($n=90$); $\kappa=0.944$ on a secondary BEAM arm. No headline metric moves under cross-vendor re-judging \\
Seeds & Seeded random tie-breaking in retrieval mandatory for stochastic multi-seed headlines (validation moved across-seed SD from 0.0 to 6.97pp). Deterministic paths (temp-0 reader, no score ties, seed verified inert) are exempt by the amendment in Supplementary Section~\ref{app:methodology-full}: their uncertainty axes are item sampling (item-paired tests, pre-registered item-set extensions) and implementation error (independent end-to-end re-execution), not seed count \\
Statistics & Wilson 95\% per cell; paired comparisons by exact two-sided McNemar; cluster/item-level bootstrap where items recur across seeds; Cohen $\kappa$ for judge agreement. Pooled $n$ is never quoted where replicates are byte-identical \\
Validation procedures & Cost gates; a four-step independent audit protocol firing after every results file and before every run over \$20 (NUMBERS APPROVED / REWORK NEEDED); provenance and reproducibility class per result (Supplementary Section~\ref{app:provenance}); ten documented intercepted false positives (Supplementary Section~\ref{app:skeptic}) \\
Pre-registration & \emph{Internally} pre-registered throughout: SHA-locked, dated protocols committed before data collection, cited where each study is reported. The Olympiad v3-Lite plan locks 12 systems $\times$ 14 benchmarks $\times$ 2 readers under a \$2{,}500 cap; \textbf{not yet submitted to OSF}; no externally timestamped registration is claimed \\
Provenance disclosure & The BEAM-10M held-in anchor (41.7\% per-replicate, 43.3\% pooled) came from an earlier experimental runner that is no longer on disk: re-judgeable from retained outputs, not end-to-end re-runnable. The shipped deterministic substitute scores item-majority 29.2\% (7/24, Wilson [14.9, 49.2]), ${\sim}$12pp below the anchor, leakage-clean; the anchor is never characterized as validated across seeds with seeded tie-breaking (Supplementary Section~\ref{sec:beam-lost-runner}) \\
\bottomrule
\end{tabular}
\end{table}

In every comparison we call matched, both arms use the identical reader with identical settings, and only what the reader is shown changes. The protocol is summarized in Table~\ref{tab:protocol} and stated in full in Supplementary Section~\ref{app:methodology-full}. Most experiments were pre-registered internally, with the hypothesis, the test and the stopping rule fixed in dated, hash-locked documents before data collection; no external registration is claimed. Below, ``pre-registered'' always means internally pre-registered in this sense. Table~\ref{tab:readers} lists the reader or readers behind each retrieval-side claim. Two stratified calibration holdouts are excluded from every headline. An adversarial audit agent re-examined every results file before a number was reported, and the ten false-positive headlines it intercepted are listed in Supplementary Section~\ref{app:skeptic}. We count benchmark questions, not attempts. Pooled $n$ is never quoted where replicates are byte-identical. Intervals are 95\% intervals (Wilson per cell, item-clustered bootstrap where items recur). A temperature-0 reader draw is not deterministic, and the measured re-draw flip rates are stated in Section~\ref{sec:limitations}.

\begin{table}[tb]
\centering
\footnotesize
\caption{Readers behind each retrieval-side claim. Three results have a second reader; the others have one.}
\label{tab:readers}
\begin{tabular}{p{6.4cm}p{6.6cm}}
\toprule
Claim (section) & Reader(s) \\
\midrule
Matched pair at ${\sim}$959K tokens, BABILong qa3 (\ref{s:selection}) & Claude Sonnet 4.6 \\
qa3 from 4K to 1B tokens of history (\ref{s:selection}) & Claude Sonnet 4.5 \\
BEAM-10M forward growth (\ref{s:selection}) & Claude Sonnet 4.6 \\
MRCR v2, 512K to 1M (\ref{s:selection}) & DeepSeek V4 Pro \\
RULER 128K, retrieval subset (\ref{s:selection}) & DeepSeek V4 Pro and Kimi K2.6 \\
Wikipedia revision histories (\ref{s:currency}) & Haiku-4.5 and qwen2.5-72b (reader swap) \\
Date-obscured write-order grid (\ref{s:currency}) & Haiku-4.5 \\
Repo-Evolution currency (\ref{s:currency}) & DeepSeek-V3.2 \\
\Ltwo{} aggregation gate (\ref{sec:architecture}) & Qwen2.5-7B-4bit \\
BEAM-60 reader swap (\ref{sec:reader-swap}) & Sonnet 4.6 and Qwen-3.5-122B (preliminary) \\
\bottomrule
\end{tabular}
\end{table}

\subsection{Measured state isolation}
\label{sec:state-isolation}

Two channels can carry state between items inside a benchmark cell: the module-level session context, which accumulates recent queries and recent \ko{} hashes, and the on-disk store cache, which accumulates retrieval side effects across runs. Both were measured on the cells where they bear on a headline, each under a pre-registration SHA-locked before any billed call, by re-running the cell with the channel removed (a per-item session reset, a scrubbed or pristine store, or both) beside a control arm that reproduces the recorded behaviour. Table~\ref{b:tab:isolation} gives the result for each cell. Both channels were live at the retrieval level wherever they were measured (the retrieved set or its order differed on 32 of 90 qa3 items, 453 of 600 gate probes, 90 to 100\% of currency probes and 43 of 45 MuSiQue cells), and on no cell did the clean re-run fall below the published figure by a margin the sample can resolve (write-order 0.9pp lower, MuSiQue 2.2pp lower on 45 cells); on the qa3 and aggregation-gate cells the published figure is the conservative one. Each bound holds for its cell and sample only: the qa3 measurement is one seed with 11 discordant pairs, the BEAM-10M cell has 20 unique items, and the MuSiQue diagnostic covers 45 single-seed cells. On BEAM-10M the two channels largely cancel: scrubbing the store without the session reset costs 5.00pp ($p=0.25$). The currency bound is task-scoped: where the gold unit sits deeper in the ranking, order can still decide what survives packing. One measured defect did matter for reproducibility: under a three-worker thread pool the iterative MuSiQue arm returned different retrieved sets on 43 of 45 cells between identical re-runs. It was fixed, the full grid was re-run single-threaded with a fresh session context per item per arm, retrieval was byte-identical across three executions of all 540 Sapience arm-cells, and the race-fixed numbers replace the earlier run's (Section~\ref{s:other}; Supplementary Section~\ref{sec:beyond-window}). The per-cell record is in Supplementary Section~\ref{sec:state-isolation-full}.

\begin{table}[tb]
\centering
\footnotesize
\caption{Measured state isolation: each cell re-run with the state channel removed, under a pre-registration locked before the run. ``Removed'' is the fully clean arm.}
\label{b:tab:isolation}
\renewcommand{\arraystretch}{1.1}
\begin{tabular}{L{2.9cm}L{2.2cm}L{1.9cm}L{3.6cm}L{3.0cm}}
\toprule
Cell & Channel & Recorded & Removed & Reading \\
\midrule
BABILong qa3, 1M (\S\ref{s:matched}) & session context & 66.67\% & 67.78\% (61/90); control 64.44\%; clean $-$ control $+3.33$pp [$-3.84$, $+10.48$] & published figure conservative; inflation above about 3.8pp excluded (one seed) \\
BEAM-10M forward growth & store cache $\times$ session ($2\times2$) & 45.0\% (27/60) & 46.67\% (28/60), McNemar $p=1.0$ & recorded figure stands; 20 unique items \\
\Ltwo{} aggregation gate, cross-episode & session context; store restore & $+11.11$pp [$+2.19$, $+21.84$] & $+15.00$pp (session reset), $+16.11$pp (pristine store); fresh seeds $+12.22$pp & published figure conservative \\
Write-order grid, current-state cells & both & 99.07\% & 98.15\% (106/108; threshold 94.94\%); per-cell margin $+66.7$ to $+74.1$pp against the published $+67$ to $+78$pp & recorded figure stands; ceiling one probe lower \\
Wikipedia revision grid & both & 99/99 & 99/99 & reproduced exactly \\
MuSiQue beyond window (45 cells, seed 42) & session context & 37.8\% EM & 35.6\% EM (pristine); gap $+2.22$pp [$-5.4$, $+6.6$] & no evidence of inflation at this sample \\
\bottomrule
\end{tabular}
\end{table}

\section{Selection with the reader held fixed}
\label{s:selection}

\subsection{The same reader at a million tokens}
\label{s:matched}

The most direct test holds the reader fixed and varies only its input. We used BABILong qa3 \citep{kuratov2024babilong}, where the reader must combine three facts about object moves scattered through long distractor text. Both arms used Claude Sonnet 4.6 on 90 questions at about one million tokens. The 90 are two blocks of 45, the second added by a pre-registered extension with its selection rule fixed before the data were drawn.

Given about 700 tokens selected by the store, the reader answered 66.67\% [56.4, 75.6]. Given the raw window of about 959K tokens, the same reader answered 34.44\% [25.5, 44.7]. The paired difference is +32.23pp, with 37 questions right only with the store and 8 right only without it (exact McNemar $p=1.5\times10^{-5}$). A cluster-robust GEE re-analysis at the item level gives $p=6.4\times10^{-6}$. The two blocks gave gaps of +33.3pp ($p=0.0026$) and +31.1pp ($p=0.0043$), so the pre-registered risk that new items would yield smaller gaps did not materialize. Five judges from three vendors agree at $\kappa=1.0$ on all 90 rows. Matching the reader isolates the effect of what the reader is shown. Full record of the matched-reader result in Supplementary Section~\ref{sec:matched-reader-qa3}.

A later measurement (December 2026, Table~\ref{tab:e1-flatrag}) separates the store's two steps and credits most of the gain to fact extraction at ingest rather than to selection. To ask whether the gain at a million tokens comes from what the store selects or from extracting facts at all, we ran plain retrieval over the same extracted facts, with the same reader (Claude Sonnet 4.6, temperature 0), the same reader prompt, the same 90 BABILong qa3 items and the same Opus 4.7 judge. FlatRAG ranks the item's extracted facts with BM25 plus MiniLM embeddings fused by reciprocal rank and shows the reader as many facts as the store did for that item (median input 642 tokens in both). It scores 60.0\% (54/90), against 66.7\% (60/90) for the store, a difference of +6.7pp [$-3.3$, +16.7] that the study cannot separate from zero (McNemar 13 vs 7, $p=0.26$). FlatRAG still beats the raw ${\sim}$959K-token window (34.4\%) by +25.6pp [+12.2, +38.9] (McNemar 34 vs 11, $p=0.0008$). Giving the reader every extracted fact (a descriptive arm, one draw) scores 67.8\% (61/90), +33.3pp [+21.1, +45.6] over the raw window, which matches the store's +32.2pp; the store's selection adds at most 6.7pp over showing every fact (95\% upper bound; point estimate $-1.1$pp). With every extracted fact in view the reader still misses about a third of the questions, so on this cell the remaining errors lie in extraction or in the reader's composition and not in the choice among facts. Chunked retrieval over the raw text at the same budget (about 640 tokens, which holds a median of 3 of an item's ${\sim}$40 extracted facts) scores 7.8\% (7/90); its contrasts hold at this matched budget only.

The three new arms (FlatRAG, chunked retrieval and a same-day Sapience re-run) were each read three times; the all-facts arm was read once and the two earlier arms (the original store run and the raw window) are single runs. At temperature 0 the reader returned byte-identical text, and the judge identical verdicts, on all 270 item-arm pairs of the three new arms, so the three draws repeat draw 1 and the uncertainty shown is over items.

\begin{table}[ht]
\centering
\small
\caption{Plain retrieval at 1M. BABILong qa3 at 1M, $n=90$ items (idx 0--89), reader \texttt{claude-sonnet-4.6} ($T=0$) via OpenRouter pinned to Anthropic, judge \texttt{claude-opus-4.7}. Accuracy is the mean over draws per item, then over items; intervals for accuracy are Wilson 95\% over the 90 items; intervals for differences are item-clustered bootstrap 95\% (10,000, seed 0). The first Sapience row and the raw-window row are the earlier runs of record (August and June 2026); the drift row checks only the Sapience arm against a same-day re-run. FLAT ranks over the 16--148 extracted facts of an item, not over the million tokens; only CHUNK retrieves over the raw text. CHUNK hit the 2,000-token output limit on 8 items per draw (24 of 270 rows); all 8 are judged wrong and scored as given. The deterministic scorer (template token equals gold) gives the same H1 numbers and 10.0\% for CHUNK; it cannot be applied to the earlier raw-window rows, which were stored without the token. The judge is the same model family as the reader; the deterministic scorer agrees with it on 894 of 900 rows. On the held-out block (idx 45--89) the five pre-registered contrasts keep their sign and class (H2 there: +24.4 [+4.4, +44.4], $p=0.043$); the two within-10-pp rows become inconclusive on 45 items (drift +2.2 [$-4.4$, +11.1]; Sapience $-$ all facts $-4.4$ [$-15.6$, +6.7]).}
\label{tab:e1-flatrag}
\begin{tabular}{>{\raggedright\arraybackslash}p{3.9cm}>{\raggedright\arraybackslash}p{4.2cm}>{\raggedright\arraybackslash}p{1.9cm}rr}
\toprule
Arm & Context given to the reader & Draws & Accuracy & 95\% CI \\
\midrule
Sapience (original run) & store-selected facts & 1 (Aug.\ 2026) & 66.7\% (60/90) & [56.4, 75.5] \\
Sapience, same-day re-run (SAPRR) & store-selected facts, current stack & 3 & 66.7\% (60/90) & [56.4, 75.5] \\
All extracted facts (ALLFACTS) & every unique extracted fact & 1 & 67.8\% (61/90) & [57.6, 76.5] \\
FlatRAG (FLAT) & hybrid-ranked extracted facts, count-matched & 3 & 60.0\% (54/90) & [49.7, 69.5] \\
Raw window (original run) & ${\sim}$959K tokens of raw text & 1 (June 2026) & 34.4\% (31/90) & [25.4, 44.7] \\
Chunked RAG (CHUNK) & ${\sim}$250-char raw-text chunks, char-matched & 3 & 7.8\% (7/90) & [3.8, 15.2] \\
\bottomrule
\end{tabular}

\medskip
\begin{tabular}{>{\raggedright\arraybackslash}p{4.6cm}>{\raggedright\arraybackslash}p{3.0cm}>{\raggedright\arraybackslash}p{3.2cm}>{\raggedright\arraybackslash}p{2.2cm}}
\toprule
Contrast (pre-registered name) & Difference, pp [95\% CI] & McNemar ($x$ only / $y$ only, $p$) & Prereg class \\
\midrule
H1 Sapience $-$ FLAT & +6.7 [$-3.3$, +16.7] & 13 / 7, $p=0.26$ & inconclusive \\
H1 same day SAPRR $-$ FLAT & +6.7 [$-2.2$, +16.7] & 13 / 7, $p=0.26$ & inconclusive \\
H2 FLAT $-$ raw window & +25.6 [+12.2, +38.9] & 34 / 11, $p=0.0008$ & positive \\
H3a Sapience $-$ CHUNK & +58.9 [+47.8, +70.0] & 55 / 2, $p<10^{-13}$ & positive \\
H3b CHUNK $-$ raw window & $-26.7$ [$-37.8$, $-15.6$] & 4 / 28, $p<10^{-4}$ & negative \\
Sapience $-$ ALLFACTS (descriptive, 1 draw) & $-1.1$ [$-8.9$, +6.7] & 6 / 7, $p=1.0$ & within 10 pp \\
Drift SAPRR $-$ Sapience original run & 0.0 [$-5.6$, +5.6] & 3 / 3, $p=1.0$ & within 10 pp \\
\bottomrule
\end{tabular}
\end{table}

A small diagnostic shows where the raw-window reader goes wrong; it covers seven failed questions in a single run and is evidence about mechanism only. None of the seven had all of its constituent facts recoverable from the raw window. Only 8 of 21 single constituents were recoverable. Given the same facts directly, the reader composed the right answer on 7 of 7. On these items the reader could not find the facts and could reason over them once found.

The store's own retrieval path also matters with the reader fixed. With Sonnet 4.5 reading both arms on qa3, the event-aware retrieval path scored 80.0\% against 52.8\% for the earlier generic path, +27.2pp on 90 paired items (Supplementary Section~\ref{app:qa3-cells}).

Frontier models used alone decline on the same task (Supplementary Section~\ref{sec:cross-vendor-qa3}; further vendors in Table~\ref{b:tab:cross-vendor-qa3}). Counting one verdict per distinct item, Gemini 3.1 Pro falls from 9 of 10 at 4K tokens to 5 of 8 at 64K. GPT-5.5 falls from 10 of 10 to 5 of 8. Claude Opus 4.7 falls from 65.0\% (13/20) to 46.7\% (14/30). Cells hold 5 to 30 distinct items, so they support the direction of the decline and nothing stronger. At its serving ceiling of about 0.89M tokens GPT-5.5 scores 13.3\% (2/15, Wilson [3.7, 37.9]). Opus 4.7 cannot fit the 1M prompt, and a model that cannot run is reported as not measurable, never scored as 0\%. These snapshots predate their successors (Section~\ref{s:limits}).

\begin{table}[ht]
\centering
\caption{Cross-vendor cortex-only collapse on BABILong qa3, reader-on-raw-passage, no Sapience retrieval. Reference: Sapience with a Sonnet 4.5 reader and the event-aware retrieval path at 1M = 84.0\% (Supplementary Table~\ref{tab:sap-fixb-scalecurve}). The Sonnet 4.6 row is the matched run used in Section~\ref{s:matched} (31/90); an earlier run (June 2026) on the same 90 items scored 31.1\% (28/90), and that earlier run is the one plotted in Supplementary Figure~\ref{fig:collapse-vs-flat}.}
\label{b:tab:cross-vendor-qa3}
\begin{tabular}{lrrrl}
\toprule
Reader & Scale & Accuracy & $n$ & Wilson 95\% CI \\
\midrule
Kimi K2 (1T MoE) & 128K & \textbf{24.0\%} & 100 item-band & [16.7, 33.2] \\
DeepSeek V4 Flash (284B MoE) & 128K & 20.0\% & 45 (provisional) & [10.9, 33.8] \\
DeepSeek V4 Flash (284B MoE) & 1M & 15.6\% & 45 (provisional) & [7.8, 28.8] \\
Sonnet 4.6 (matched-family Anthropic) & 1M & \textbf{34.4\%} & 90 paired & [25.4, 44.7] \\
\bottomrule
\end{tabular}
\end{table}

\subsection{Past the window}

\begin{figure}[tb]
\centering
\includegraphics[width=0.92\textwidth]{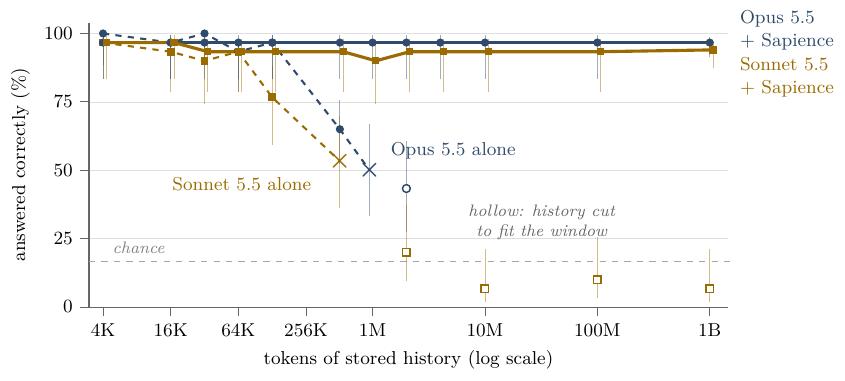}
\caption{BABILong qa3 accuracy against stored-history size (4K to 1B tokens) for Opus 5.5 and Sonnet 5.5 on their own (dashed) and with Sapience (solid). $\times$ marks the last length a reader on its own reads whole; hollow points give that reader the history cut to fit its window. Each point has 30 items, except Opus 5.5 alone at 512K (60) and the Sapience points at 1B (Opus 5.5 300, Sonnet 5.5 100).}
\label{s:fig-scale}
\end{figure}

Figure~\ref{s:fig-scale} runs the same task as the stored history grows from 4K to 1B tokens, with two current readers, Claude Opus 5.5 and Claude Sonnet 5.5, each on its own and each behind Sapience. Every point is measured, and every cell is scored by one fixed final-answer rule with the benchmark's official qa3 scorer. With Sapience, Opus 5.5 answers 29 of 30 at every length from 4K to 100M tokens and 290 of 300 at 1B (96.7\%, three draws of the same 100 items, item-clustered 95\% [91.3, 98.8]); Sonnet 5.5 answers 27 to 29 of 30 and 94 of 100 at 1B. On their own the same readers decline as the history grows. Opus 5.5 answers 93 to 100\% up to 128K, 65.0\% (39/60, 60 items in two batches) at 512K and 50.0\% (15/30) with the 1M history trimmed to about 940K tokens to fit its window; Sonnet 5.5 answers 76.7\% (23/30) at 128K and 53.3\% (16/30) at 512K. Past the window a model on its own can only be given the history cut to fit, and there it scores 43.3\% (13/30; Opus 5.5 at 2M) and 6.7 to 20.0\% (Sonnet 5.5, 2M to 1B), against a six-location chance rate of 16.7\%. The arms share the questions and answers of items 0 to 29 (Opus 5.5 alone at 512K adds 30 more; the 1B Sapience points use items 0 to 99), each length has its own history, and histories above 1M are our extension of BABILong qa3. Sapience's reader input stays under 1,600 tokens at every length (median about 800). For 26 of the 30 items that input is byte-identical at every length from 4K to 100M, so the eleven Sapience points there are not eleven independent tests: they show that the store selects the same facts as the history grows. These cells are descriptive, and they extend the matched result rather than standing as a separate headline.

An earlier series with Claude Sonnet 4.5 as the reader covers the same task with $n=100$ items per scale (Supplementary Figure~\ref{fig:collapse-vs-flat}). With that reader Sapience holds an 83 to 87\% band on qa3 from 4K to 1M tokens, $n=100$ item-paired at every scale, on a single seed and therefore provisional; the 256K to 1M cells are one effective measurement, because ingest extraction saturates there. On fresh corpora built with the benchmark's official generator it scores 82.3\%, 81.7\% and 81.7\% at 2M, 5M and 10M tokens, run at three seeds ($n=100$ per scale per seed, $n=300$ pooled; pooled Wilson 95\% [77.6, 86.2] / [76.9, 85.6] / [76.9, 85.6], item-clustered 95\% [74.7, 89.3] / [74.0, 88.7] / [74.0, 88.7]). At 100M tokens the item-clustered score is 79.7\% [71.7, 87.3]. At 1B tokens it is 82.0\% [74.3, 89.0] on $n=100$ items, inside the pre-registered band. The item-paired difference from 100M is +2.3pp [$-3.7$, +8.7], so no difference is detectable. The 1B corpora use PG-19 filler with a within-item unique-token fraction of 0.78 to 0.80. Full record in Supplementary Section~\ref{sec:sap-babilong}.

 The store hands the reader 687 tokens at 1B and 685 at 100M. From 2M to 10M the ingest-time extractor recovers the same event set at every scale, so the flatness there is scale invariance by construction. At 1B it recovers every needle (100/100) and holds 1 to 6 more extracted events than the 100M store on 76 of the 100 items, and retrieval deduplicates on text, so repetition cannot add a correct event. The flat line shows that the store keeps finding the same few facts as the history grows. It does not show that the reader reasons over a billion raw tokens. The extractor is also closed-vocabulary and adapted to this task's events, so the result speaks for this task family. On disjoint item sets, two frontier models on their own, given their full 1M-token window on the start of the item, score 3/30 = 10.0\% (Sonnet 5, items 0 to 29, ${\sim}$727K gpt2 tokens kept) and 10/70 = 14.3\% (Gemini 3.8 Flash, items 30 to 99), reported separately and never pooled. Both sit at the six-location chance rate on items with no needle in view, as the construction predicts, since the needed facts lie outside the first 1M tokens on 96 of 100 items.

In Figure~\ref{s:fig-scale} only measured points are drawn: the lines join measured points, and nothing is interpolated or extrapolated. The Opus 5.5 $\times$ is the 1M history trimmed to about 940K Claude tokens and is plotted at that length, while every other point sits at BABILong's nominal length; the Sonnet 5.5 $\times$ is at 512K. The Opus 5.5 point at 512K pools 60 items run in two batches. The Opus 5.5 point at 1B pools three draws of the same 100 items, so its interval is item-clustered (95\% [91.3, 98.8]); every other bar is a Wilson 95\% interval. The Sonnet 5.5 + Sapience points are shifted right by a factor of 1.07 for legibility, and the dashed grey line marks the six-location chance rate of 1/6. Every cell is scored by one fixed final-answer rule with the official qa3 scorer. Sapience's reader sees only what the store selects, a median of about 800 tokens, so the solid lines reflect selection rather than reading over the raw history; for 26 of the 30 items that input is identical at every length from 4K to 100M. The earlier Sonnet 4.5 series and the BEAM-10M panel are in Supplementary Figure~\ref{fig:collapse-vs-flat}, and per-point provenance is in Supplementary Section~\ref{app:fignotes}.

A second benchmark checks the result on conversational history, where an answer must be assembled from many sessions (Supplementary Section~\ref{sec:frontier-10m-measured}, Table~\ref{b:tab:frontier-10m-collapse}). On a forward-growth BEAM-10M construction, a Sonnet 4.6 reader given its full native window, the first ${\sim}$935 to 980K tokens of the history with the gold present in the window by a token-overlap check, answers 0/20 non-abstention questions (Wilson [0, 16.11]). That arm is a single run. \ruled{W8}{By the token-overlap check the answer} is inside the window the reader reads, so the zero is not a by-construction abstention; the store holds the whole 10M history and the reader-only arm its head. It is a beyond-window measurement on the head of a 10M-scale history. With the store in front of the same reader, Sapience answers 45.0\% of the same 20 items (Wilson [25.82, 65.79]). Its three replicate runs give a byte-identical correct set. The paired test gives $p=3.9\times10^{-3}$ on 9 against 0 discordant items. Counting all 24 held-in items and crediting correct abstentions, the conservative view is 9 against 2 ($p=0.065$).

\begin{table}[tb]
\centering
\caption{Measured cortex-only collapse at the 10M-token tier (forward-growth BEAM-10M, same items, same Sonnet-4.6 reader). Provenance for both arms: Supplementary Section~\ref{app:provenance}.}
\label{b:tab:frontier-10m-collapse}
\small
\begin{tabular}{L{4.9cm}rrL{3.7cm}}
\toprule
Configuration & Non-abstention acc. & $n$ & note \\
\midrule
Sapience+Sonnet 4.6 @ 10M & \textbf{45.0\%} & 24 uniq (3$\times$) & $\kappa=1.0$; re-meas.\ Aug.\ 2026; Wilson [25.82, 65.79] ($n=20$ non-abst) \\
Sonnet 4.6 on its own, raw window, ${\sim}$187K proxy & \textbf{0.0\%} & 40 & truncated tail; 10.42\% pooled $n=48$ (2-seed) \\
Sonnet 4.6 on its own, raw window, ${\sim}$935--980K full-window & \textbf{0/20} & 20 & gold in-window; Wilson [0, 16.11] \\
\bottomrule
\end{tabular}
\end{table}

On OpenAI's MRCR v2, 8-needle items of 512K to 1M tokens graded by the dataset's own grader, Sapience with a DeepSeek V4 Pro reader scores 97.7 against a published 96.3 for GPT-6 Astra (Supplementary Section~\ref{sec:mrcr}). Three runs scored 97.7, 99.9 and 97.7, with an item-clustered interval of 95.4 to 99.95 that contains the published value, so the two tie and we make no ordering claim. Here a tie means the published reference value lies inside our interval; it is not a matched head-to-head or an equivalence test. The 97.7 is the original run, and the three runs pool to 98.4. The cell has $n=30$ items and one reader vendor, and the vendor value is OpenAI's published figure, not our run. The store's reader read a median 15.5K tokens per item against 778K for a full-window reader.

\subsection{Inside the window, and what a query costs}

Inside the window every fact is present, and on retrieval-class tasks, where a strong reader already recovers the evidence, the design predicts a tie (Supplementary Section~\ref{sec:ruler-128k}). Fitting the window is not sufficient by itself, as the 959K-token result above shows; the tested instance is the RULER retrieval subset. On RULER 128K \citep{hsieh2024ruler}, 11 retrieval-class tasks of the official 13-task suite with the official string-match scorer, DeepSeek V4 Pro read both arms with its reasoning mode off. Over three corpus seeds and 264 paired items the store's payload scores 95.8 against 93.9 for full-context reading, a paired difference of +2.0 [$-0.8$, +4.7] on the full response and $-0.3$ [$-2.5$, +1.8] on the answer line. The store-fed reader reads about 29x fewer tokens. A second matched reader, Kimi K2.6, leads on the full response (+3.9 [+1.6, +6.2]). It ties on the answer line (+2.3 [0.0, +4.7]). On both readers every difference sits on question-answering phrasing under the strict string match, so the tie is reader-dependent and we do not claim a reader-invariant one. On the full 13-task suite Sapience is at or below full context.

Selection also changes what a question costs (Section~\ref{sec:discussion}). At the 10M-token tier the reader's input is measured at a mean of ${\sim}668$ tokens, so a query costs ${\sim}\$0.006$ at list price after a one-time ingest. On this task the ingest runs a local extractor and makes no API calls; it took about 0.75\,s per item at 10M tokens and about 83\,s per item at 1B tokens on one Mac Studio, so in API spend the store is cheaper from the first query. We have not priced that local compute. Loading the full 10M-token history into a frontier model on its own costs ${\sim}\$30$ per query in input alone, an input-token price calculation rather than a measured call, so the ratio is more than 1000x (the strict full-ingestion ratio is ${\sim}5000\times$, and we report the conservative figure). The comparison is per query on long histories and does not apply to short tasks, where the reader works directly.

\section{Current truth when answering}
\label{s:currency}

Long histories contain facts that change, and the question addressed here is whether answering from $\mathrm{current}(S)$ matters. On real Wikipedia revision histories it does (Supplementary Section~\ref{sec:wiki-realism}, Table~\ref{b:tab:wiki-realism}). We built chains from 36 curated articles sampled on a semiannual grid from 2013 to 2026, with real revision timestamps defining chain order. Sapience never sees the in-text dates and relies only on write order, while the baseline arms see any dates in the prose. A screen removed the four famous offices the reader already knew, keeping 11 chains that score 0/3 unaided ($n=99$ current-state probes, Haiku-4.5 at temperature 0, three seeds).

Sapience beats naive relevance retrieval by +40.4pp (McNemar $b=0$, $c=40$). The three seeds reuse the same articles and needles, so the replication unit is 3 article-set configurations, and we attach no probe-level significance level to that margin. Aggregated by cell instead of by probe the gap is +29.63pp [+11.86, +47.40]. At the article level the paired sign test is 7 to 0 with 4 ties (exact $p=0.016$). Naive retrieval held both the stale and the current value in 72/72 dateless probes and was wrong only because it could not tell which was current. An order-aware baseline that re-sorts the same hits into ingest order closes the gap, so the claim is over naive relevance retrieval only. With the reader swapped to an open qwen2.5-72b model the direction holds at +26.3pp (no significance attached, the same 3-configuration limit). Sapience asserts a stale value on 0 of 99 probes under both readers. The magnitude does not transfer, since under that reader the order-aware baseline is ahead of Sapience. The sub-claim that the advantage grows as date signals thin out is inconclusive.

\begin{table}[tb]
\centering
\caption{Real Wikipedia revision histories, current-state accuracy (\%) by arm and date-signal stratum (pooled 9 cells, 3 seeds, $n=99$). Reader Haiku-4.5 temp 0, matched. Sapience $=$ \Lone{}+\Ltwo{}. Primary number independently audited, with one secondary claim softened (Supplementary Section~\ref{sec:wiki-realism}); provenance: Supplementary Section~\ref{app:provenance}.}
\label{b:tab:wiki-realism}
\begin{tabular}{lrrrrr}
\toprule
Stratum & Naive RAG & Order-aware RAG & \Lone{} & \textbf{Sapience} & Full-ctx (full) \\
\midrule
Dateless ($n=72$) & 54 & 100 & 100 & 100 & 94 \\
Signal ($n=27$)   & 74 & 93  & 100 & 100 & 100 \\
All ($n=99$)      & 60 & 98  & 100 & 100 & 96 \\
\bottomrule
\end{tabular}
\end{table}

A synthetic grid isolates the mechanism (Supplementary Section~\ref{sec:write-order}). When every value carries a timestamp, the timestamp resolves currency, and on the dated version of the grid a naive baseline ties Sapience. We therefore removed every reader-visible date (an independent audit found 0 date signals across 4{,}486 line texts), so write order is the only currency signal. The grid crossed chain depths of 3, 6 and 8 with two stream lengths and three seeds, with Haiku-4.5 as the reader. Naive relevance retrieval fell from 55\% at depth 3 to 22 to 33\% at depths 6 and 8, while Sapience held 96 to 100\%. On the deep-chain cells the paired separation is +67 to +78pp (McNemar $b=1$, $c=78$, $p<0.0001$). Naive retrieval had retrieved both values in 27/27 probes we checked. The order-aware baseline again recovers to parity ($p=0.125$), so the advantage is write-order tracking and nothing more. The grid is synthetic with a single reader.

The same mechanism shows up on real software histories, on the probes of one purpose-built instrument (Supplementary Section~\ref{sec:repo-evolution}). On 42 probes across Django, LiteLLM and huggingface\_hub, with a shared DeepSeek-V3.2 reader, Sapience beats a strong flat retrieval baseline by +50.0pp (McNemar 18 to 0, $p<0.0001$), a hardened agentic-grep loop by +44.4pp and an LLM-maintained notes file by +44.4pp on the pre-registered currency-and-supersession endpoint. Against a dense vector store over the same stream the pre-registered cell does not separate (+14.3pp, $p=0.30$). A later, independently audited extractor cycle closes that gap on the 63 of 71 probes both arms answered, 56 against 31, or +39.7pp [+27.0, +52.4] (McNemar $b=26$, $c=1$). The vector-store arm is Mem0's retrieval substrate with its native extraction disabled by a regression, so a working-extraction Mem0 could differ. The non-chain contrast against the vector store is not significant and is never phrased as a win. Questions about the full ordered history of a value, rather than its current state, remain a measured Sapience weakness, at ${\approx}$0\% on deep chains.

\section{Replay from the store against forgetting}
\label{s:learning}

The second half of the title concerns the weights. A model fine-tuned on new material loses much of its previously acquired knowledge, and rehearsal of old material is established practice \citep{robins1995,rolnick2019,vandeven2020}. We test the architectural loop, in which replay is drawn from the system's own store, and whether controls can attribute the retention gain to the replayed content (Supplementary Section~\ref{sec:l3-results}). In the forgetting experiments reported below (the primary test, the second family and domain pair, the two controls, the git-history corpus and the 72B cell) the replay set is the phase-1 training rows, replayed verbatim; the replay-format cell in the next paragraph is the exception.

What is specific to the store shows first in the form of the replay. A cell compared replay forms at a matched token budget, where structured atomic replay retained 93.2 to 95.7\% against 83.4\% for generated documentation prose over the identical facts, on one corpus, one repo family and one 8B model, with the prose generated rather than real documentation (Supplementary Section~\ref{sec:l3-structraw}); replaying only the values the store marks current is the subject of Section~\ref{s:current-learning}.

\begin{figure}[tb]
\centering
\includegraphics[width=0.98\textwidth]{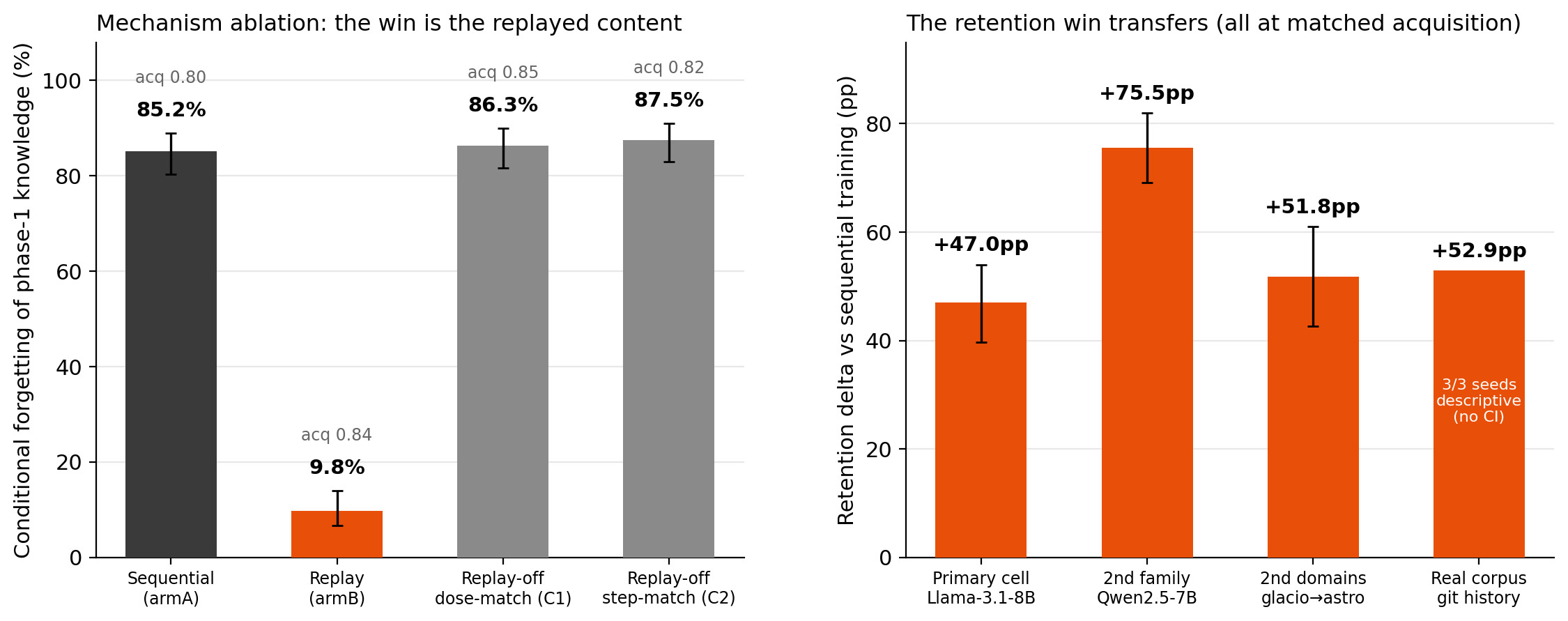}
\caption{Replay from the store (the phase-1 training rows, replayed verbatim) prevents forgetting through the replayed content. \textbf{Left} shows the share of first-domain facts, answered correctly before second-domain training, that are lost after it (Qwen2.5-7B, $n=256$ pooled over 3 seeds, 95\% intervals). Sequential training (armA) forgets 85.2\%. Replay (armB) forgets 9.8\%. The two replay-off controls, one matched on new-domain training (C1) and one on total optimizer steps (C2), return forgetting to the sequential level. The number above each bar is acquisition of the second domain, matched across conditions. \textbf{Right:} reduction in forgetting relative to sequential training on the primary test, a second model family, a second domain pair and a real git-history corpus (three seeds each; 95\% intervals on the first three, the real-corpus bar descriptive with no interval). Acquisition was non-inferior at a post-hoc 5pp margin on the first two tests, at parity in point estimate on the domain-pair test ($-0.7$pp) with too few items to certify non-inferiority, and within overlapping intervals on the real corpus.}
\label{s:fig-retention}
\end{figure}

Two replay-off controls attribute the retention gain reported below to the replayed content (Figure~\ref{s:fig-retention}, left). On Qwen2.5-7B, a model family other than the primary experiment's, one control matched the new-domain training and the other matched replay's total optimizer steps. Conditional forgetting was 86.3\% and 87.5\% for the controls against 85.2\% for sequential training and 9.8\% for replay ($n=256$ pooled). Acquisition was unchanged across all four arms (0.80/0.84/0.85/0.82, overlapping intervals), and both controls are formally non-inferior to sequential training on acquisition at the 5pp margin. The replayed material explains the retention, as CLS predicts. Extra training and extra steps do not explain it. Because the replay set here is the phase-1 training rows replayed verbatim, these controls do not compare replay of rows written from the store in other words with replay of the raw training examples (Supplementary Section~\ref{sec:l3-scope}).

The primary experiment was pre-registered internally (Supplementary Section~\ref{sec:l3-primary}). A model adapted with low-rank adapters (LoRA) learned one synthetic domain of facts, then a second, and a deterministic scorer graded both. Trained on the second domain alone, it forgot 47, 55 and 61pp of the first across three seeds. With replay from the store it forgot 14, 1 and 7pp. The pooled item-cluster bootstrap reduction is 47.0pp [39.7, 54.0], with per-seed McNemar $p<0.001$.

The result counts only if the replay model learned the new domain as well, since a model that learns less also forgets less. Replay acquired the second domain at 77, 89 and 72\%, against 88, 64 and 66\% for sequential training. At a 5pp margin chosen after data inspection, the one-sided 97.5\% lower bound on the acquisition difference is $+0.3$pp (point estimate $+6.7$pp). The conservative independent-samples bound is $-0.2$pp, so we claim non-inferiority with a favourable point estimate and do not claim superiority.

The effect transfers beyond the primary setup (Figure~\ref{s:fig-retention}, right). On Qwen2.5-7B the reduction is 75.5pp [69.1, 81.9], with acquisition non-inferior at the same margin. On a second, unrelated domain pair it is 51.8pp [42.7, 61.0], with acquisition at point-estimate parity ($-0.7$pp) and a non-inferiority bound ($-7.0$pp) that does not clear the margin. On 313 post-cutoff facts mined mechanically from a real git history, replay retained 93.5\% of prior knowledge against 40.6\% for sequential training at matched acquisition of the new facts. That mean +52.9pp held on 3/3 seeds and is reported descriptively, without a significance stamp, because the scorer measures token overlap rather than exact match. On the same real-history instrument a tuned L2-SP regularization baseline retained 66\% against replay's 93\%, a ${\sim}$27pp gap (pooled item-cluster 95\% CI [23.0, 31.9]); the baseline under-acquired the new facts on two of three seeds, which inflates its retention, so the gap is a conservative lower bound on replay's advantage.

\begin{figure}[tb]
\centering
\includegraphics[width=0.95\textwidth]{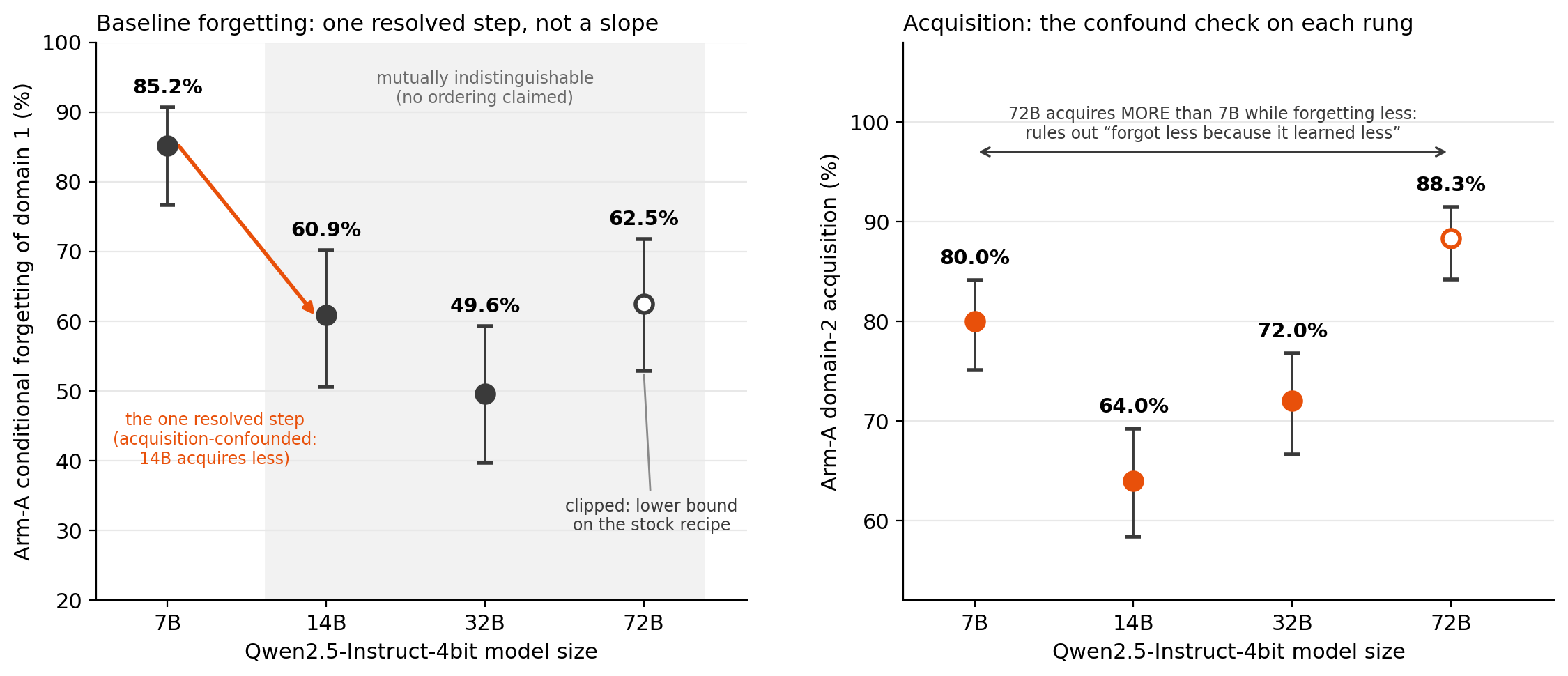}
\caption{The \Lthree{} scale ladder at fixed knowledge load ($L_0=720$ facts, byte-identical pharma$\to$deepsea instrument, Qwen2.5-Instruct-4bit, stock learning rate $1\times10^{-4}$ at every rung, 3 seeds per rung including the 72B rung). \textbf{Left:} arm-A (sequential-SFT) conditional forgetting of domain-1 knowledge, with item-cluster-deflated Wilson 95\% intervals, the conservative test, since the same ${\sim}97$ items recur across seeds. The ladder is \emph{one resolved step, not a slope}: 7B separates from every larger rung, while 14B, 32B and 72B are mutually indistinguishable and no ordering among them is claimed, which is why no line is drawn through them. The single resolved step (7B$\to$14B) is itself acquisition-confounded: the 14B rung acquires the new domain significantly less. The 72B marker is open because gradient clipping required for training stability at that scale was retained while the smaller rungs ran unclipped, making that point a lower bound on the stock recipe. \textbf{Right:} arm-A domain-2 acquisition per rung (Wilson 95\%), the check that a lower forgetting rate is not bought by learning less; the 72B rung acquires \emph{more} than the 7B rung while forgetting substantially less, which is what makes 7B-versus-72B the cross-rung comparison we rely on. Load is held fixed while capacity grows roughly tenfold, so the whole ladder carries a load-to-capacity confound; we do not extrapolate beyond 72B.}
\label{b:fig:l3-ladder}
\end{figure}

The effect persists at 72B parameters (Supplementary Section~\ref{sec:l3-ladder}, Figure~\ref{b:fig:l3-ladder}). In a three-seed experiment with both arms at the same learning rate, replay cut conditional forgetting from 62.55\% to 4.25\%, an item-clustered reduction of 58.93pp [52.25, 65.62], with acquisition of the new domain matched or better on all three seeds. Gradient clipping was required for stable training at 72B and was retained in both arms while the smaller rungs ran unclipped; clipping biases forgetting down, so the 72B cell is not a like-for-like comparison with the smaller rungs. The accompanying ladder holds the knowledge load fixed while capacity grows roughly tenfold, so it carries a load-to-capacity confound, and we make no claim about how the effect scales.

\section{Current truth when learning}
\label{s:current-learning}

The cells above use mutually consistent updates. Real corpora contain internal contradictions, and replay that protects old knowledge also protects superseded values (Supplementary Section~\ref{sec:l3-conflict}). On genuine value flips and API renames mined from production git histories (27 conflicting items, every superseded item carrying its prior value), replay gives a large persistent-retention gain over naive sequential training, 92.6\% against 58.2\% (+34.4pp, per-seed McNemar $p<10^{-3}$). It also has the highest composite current-world accuracy of the three arms, 87.1\% against 83.1\% for tuned L2-SP and 75.3\% for naive training. It incurs a measured staleness tax, with 17.3\% of superseded probes returning the old value against 0\% for naive training. Against the L2-SP baseline the retention margin is direction-consistent on 3/3 seeds and not statistically separated.

Drawing the replay corpus from $\mathrm{current}(S)$ instead of all of $S$ removed the tax. Under generic replay 14 of 81 superseded probes across three seeds returned the old value. Under replay restricted to the facts the store marks current, none did (0/81; pooled item-cluster 95\% CI on the difference [$-27.2$, $-8.6$]pp, direction-consistent on 3/3 seeds; 95\% upper bound on the true rate 12.5\% at $n=27$ items). Zero observed stale responses is not a claim that the true rate is zero. This endpoint counts emissions of superseded values only; whether the new value was learned is measured separately, in the endpoint reported at the end of the next paragraph. Persistent retention was non-inferior at a prospectively locked 5pp margin and directionally higher (95.8\% against 92.6\%). Composite current-world accuracy rose to 90.7\% from 87.1\% (95\% CI [+1.3, +6.0]pp), the best composite of any arm in the programme.

 Excluding the superseded facts removed 162 replay rows, 30.0\% of replay rows and 22.8\% of replay tokens. A volume-matched arm that removed an equal number of non-superseded rows left the tax at 13.6\%. It cost 7.9pp of retention. The effect follows from which content was excluded, not from replaying less. Update-correctness improved (45.7\% $\to$ 58.0\%) but remains below the no-replay arm's 61.7\%, an open issue; the gap is 3 of 81 probes (47 against 50), about one item per seed, and none of the remaining errors is an old-value emission (0/81 above). The volume-matched arm was not in the locked pre-registration; it was added at build time, recorded by hash before any new-arm training, and is labelled an unregistered verification arm. The cell covers one instrument of real configuration and API facts, one 8B base model and 27 superseded items, and three seeds establish direction consistency rather than a $p$-value.

Taken with Section~\ref{s:currency}, this result supports the use of one versioned store. Answering from $\mathrm{current}(S)$ beats naive relevance retrieval on changed facts. Learning from $\mathrm{current}(S)$ removes the stale values that generic replay preserves. The two experiments were run separately, on different instruments, and a full longitudinal system in which one store drives both over time remains to be measured.

\section{Other measured results}
\label{s:other}

Several further results are reported in full in the supplementary material and summarized here with their governing caveats. Supplementary Table~\ref{tab:evidence-map} indexes every cell in the programme.

The consolidation tier has one measured system-level function (Section~\ref{sec:architecture}). A write-time aggregation gate materializes exact distinct counts, and on the 72 of 180 probes whose target group the aggregate index covers it beats a compute-matched LLM counter emitting the identical sentence by +22.8pp [+8.1, +38.2] (6/6 seeds). The same contrast runs $-3.3$pp [$-5.0$, $-1.7$] against the gate on trend questions, and the two subsets are always reported together. Single-episode controls stay exactly neutral. Beyond a generic write-time pass, the pooled cross-episode contribution is not separable at $n=360$ (+9.7pp, CI [$-1.2$, +21.1]). Broader semantic and schema consolidation is implemented and not established.

Against other memory systems (Supplementary Section~\ref{sec:memhead}), the shipped product scores 89.47\% [86.08, 92.12] on LongMemEval-S held-in ($n=399$, single seed). On a re-judge of the same held-in set it beats tuned Mem0 with the identical answer reader, 88.5\% against 63.2\% (+25.3pp), a whole-product comparison, not a retrieval-only one. On BEAM-10M under a matched protocol, Sapience is at parity with Hindsight's stored retrieval (0.510 against 0.496 on the held-in questions, intervals including zero). Hindsight's pipeline did not reproduce its published LongMemEval-S headline under matched Sonnet conditions on our hardware.
Table~\ref{b:tab:lme-cells} gives the LongMemEval-S headline cells and Table~\ref{b:tab:beam-cells} the BEAM-10M cells; each BEAM-10M row is a different construction, named in its row, and the rows are reported side by side, not pooled.

\begin{table}[tb]
\centering
\caption{LongMemEval-S held-in headline cells (Sap+Sonnet, router off, Sonnet-judged temp 0). Locked May 2026.}
\label{b:tab:lme-cells}
\begin{tabular}{llrrrl}
\toprule
Cell & Configuration & Accuracy & n & Seeds & Wilson 95\% CI \\
\midrule
A & multi-seed lock & \textbf{90.00\%} & 300 (eff.\ 60) & 5 & [79.9, 95.3] (eff.\ $n=60$) \\
B & held-in n=399 (seed 42) & \textbf{89.47\%} & 399 & 1 & [86.08, 92.12] \\
\bottomrule
\end{tabular}
\end{table}

\begin{table}[tb]
\centering
\caption{BEAM-10M cells, one construction per row as named in the row (Sonnet-judged temp 0): cell D is a within-set comparison on the holdout-inclusive BEAM-60 subset and cell E carries a leakage risk. The runner exposes no seed parameter; the ``Seeds'' column counts temp=0 replicates, not independent stochastic seeds.}
\label{b:tab:beam-cells}
\small
{\setlength{\tabcolsep}{4pt}
\begin{tabular}{l L{5.2cm} r r r l}
\toprule
Cell & Configuration & Accuracy & n & Seeds & Wilson 95\% CI \\
\midrule
C & Sap+Sonnet, standard held-in (shipped deterministic stack; historical anchor: Supplementary Section~\ref{sec:beam-lost-runner}) & 29.2\% & 24 & 5 rep & [14.9, 49.2] \\
D & Sap+Qwen-3.5-122B, BEAM-60 subset (holdout-inclusive; within-set only) & 44.4\% & 36 & 1 & [29.5, 60.4] \\
E & Sap+Sonnet, true 10M tier (54 items $\times$ 3 seeds; leakage-risk, see Supplementary Section~\ref{sec:memhead}) & \textbf{36.4\%} (59/162) & 162 & 3 & [29.4, 44.1] \\
G & Sap+Sonnet, forward-growth 10M endpoint (non-abst.); re-meas.\ Aug.\ 2026 & \textbf{45.0\%} & 20 non-abst & 3 rep & [25.82, 65.79] ($n$=20) \\
\bottomrule
\end{tabular}}
\end{table}

On MuSiQue within the window, iterative retrieval gains +36.67, +48.33 and +31.67pp at 2, 3 and 4 hops over single-pass retrieval through the same retriever and reader, and a FiD-style strong-selection baseline ties it within the window; at the answer-family unit the 2-hop and 4-hop gains are significant and the 3-hop gain carries direction only, since its 40 items fall into 4 answer families. Beyond the window the paired point estimates run +35.6 to +41.1pp against a truncated full-context reader, reported as direction only, with 74 to 79\% of the delta carried by a single answer family (Supplementary Section~\ref{sec:beyond-window}).

The reader sets the accuracy level once the store does the selection. Llama 4 Scout, whose advertised window is 10M tokens, could be served only to ${\sim}$131K, 76$\times$ below the advertised figure, where its qa3 accuracy fell from 36.7\% at 4K to 10.0\% ($n=30$ per cell, single run, provisional). In Sapience's reader slot the same model held a flat 37 to 47\% band from 128K through 1M-scale corpora, and our pre-registered prediction that it would reach 70 to 90\% was falsified. Further positive cells sit in the supplementary material with their caveats. HippoRAG-2 at the currency-at-scale regime scores 15.5\% against Sapience's 84.0\% (single run, three cross-vendor judges, the baseline out of domain there; Supplementary Section~\ref{app:hipporag}); the within-Sapience retrieval contribution is +27.2pp and the cross-generation gap +50.00pp, which is never a matched-reader comparison (Supplementary Section~\ref{app:qa3-cells}); at an in-window 128K cell, cortex-only Gemini 3.1 Pro and Opus 4.7 both land at roughly half the scale-matched cortex-only Sonnet 128K cell (single-seed, $n=12$ to 15, wide overlapping Wilson CIs, directional, not a ranking); a native-HF 10M configuration, a different item draw used as an aggregate cross-check only, reads 87.7\% [83.5, 90.9] (Supplementary Section~\ref{app:frontier-extra}). Sonnet 4.6 and Qwen-3.5-122B coincide at 44.4\% on a 36-item BEAM subset (single runs; caveats in Section~\ref{sec:reader-swap}).

\section{Ablations}
\label{sec:ablations}

The architecture is stacked as \Lone{} + \Ltwo{} + \Lthree{} + router + cortex. This section reports the per-layer evidence accounting and the retrieval-side null variants.

\subsection{Per-layer evidence accounting (no stacked table)}

We do not present a single stacked \Lone{} / \Lone{}+\Ltwo{} / \Lone{}+\Ltwo{}+\Lthree{} ablation table on BEAM-10M held-in, because no matched stacked ablation has been run: the candidate cells come from different lineages (different reader and sample configurations, different provenance), and stacking them would present a matched component ablation that does not exist. A matched stacked ablation is future work. Until it exists each layer's evidence is reported in its own section under its own provenance, and Supplementary Table~\ref{tab:evidence-map} indexes every cell with its status: \Lone{} carries the headline cells (Supplementary Sections~\ref{sec:memhead}, \ref{sec:frontier-10m-measured}); the \Ltwo{}-on-BEAM and \Ltwo{}-on-LongMemEval-S contributions are null within CI while the internally pre-registered system-level test on the layer's designed function is positive with a mapped boundary, its attribution resolved to deterministic count correctness on covered groups (Section~\ref{sec:architecture}); \Lthree{}'s factual-LoRA V1 scores 96 to 100\% in distribution and 16.7\% and 8.3\% on BEAM-10M, motivating the procedural V2 redesign, while its replay-interference line carries the mechanism-verified consolidation positive of Section~\ref{s:learning} (full record: Supplementary Section~\ref{sec:l3-results}). The per-benchmark nulls on \Ltwo{} and \Lthree{} show no measurable contribution in those regimes. Because those benchmarks may not exercise the long-horizon cross-system function CLS theory assigns to the layers (Section~\ref{sec:discussion}), the nulls neither establish nor falsify the layers' general architectural necessity.

\subsection{Six retrieval-side interventions that did not help}

Six independent retrieval-side interventions failed to move the BEAM-10M held-in aggregate: cross-encoder rerank, active reader-driven multi-pass retrieval, a CoT plan-first prompt, Haiku-driven query expansion, a \ko-importance prerank, and self-consistency voting, all at ${\sim}$0pp net. Listing them protects against the reading that the headline came from the one intervention that worked; per-variant configurations and statistics are in Supplementary Section~\ref{app:nulls}. The bottleneck on BEAM-10M is therefore not at the retrieval-set or rerank layer; it is upstream at ingestion (structural metadata dropped in conversion to the \ko{} store) or downstream at reader composition.

\subsection{A1 verifier impact}

The locked A1 v1 cell at single-seed $n=24$ reports a \textbf{45.8pp} reduction in confident-wrong rate (58.3\% to 12.5\%) at zero accuracy cost (41.7\% both arms; McNemar $p=1.0$ on this $n$; the magnitude is informative even where power is limited). Selective abstention is a real lever, shipped behind its configuration flag, off by default, and not yet validated across multiple seeds; the per-arm table, per-category mechanism, negative v2/v2.1/v2.2 iterations, and the escalation gate are in Supplementary Section~\ref{sec:calibration}.

\section{Discussion}
\label{sec:discussion}

The hybrid design moves the cognitive bottleneck at long context away from recovering every required fact, with its role, from a distractor-dense million-token window, a task at which the cortex performs poorly. The bottleneck becomes reasoning over a small retrieved set, at which the cortex performs well.

\subsection{Why the hybrid architecture sidesteps long-context constituent-access failure}

Two mechanisms operate on top of one another in the cortex-only long-context collapse. \textbf{Selective forgetting and attention attenuation}: \citet{liu2023lostmiddle} showed U-shaped retrieval accuracy as a function of insertion position, a property of how cortex-only readers allocate attention across a long input. And \textbf{in-window selection and role-retention failure}, the mechanism Supplementary Section~\ref{sec:frontier} isolates: the relevant facts are present in the active window, but the reader cannot recover them all with their roles intact from distractor-dense text (per-constituent recall 8/21; 0 of 7 probed items fully recoverable), while composition over the same facts supplied directly succeeds on 7 of 7. We call this the Attention-and-Retention (\anr) mechanism; here a recovered fact means the fact together with the precise role it plays in the multi-hop chain. The measured failure is therefore role-preserving constituent access at long context, not composition over facts the reader has already recovered; that access step is what does not survive distractor density at scale. (Role retention is our hypothesis for why access degrades; the diagnostic measures access, not the retention of roles per se.) BABILong qa3 at 1M isolates the axis cleanly, placing short, lexically distinct 3-hop object-location facts inside multi-million-token distractor text so that the long-range difficulty is isolated from lexical difficulty. The matched-reader measurement there makes the collapse concrete (the same frontier model answers on its own at 34.4\% from the raw ${\sim}$959K-token window and at 66.7\% from ${\sim}$700 retrieved tokens ($n=90$ item-paired)). The diagnostic locates that collapse in the in-window recovery of the constituents rather than in the inference over them. (A Gemini 1M pilot cell is excluded under the attempt-pooling rule; Supplementary Section~\ref{app:frontier-extra}.)

Sapience sidesteps \anr{} architecturally, by decomposing the cognitive task rather than by prompting or extending the window: \Lone{} surfaces only the relevant ${\sim}20$ \ko s, the router decides which retrieval path serves the query type, and the cortex composes over that small structured set. Multi-hop reasoning at long context becomes (retrieval + small-scale composition) rather than (in-window constituent access across the full window + composition), so the failure mode does not arise; the long-range selection step it requires has been factored out at the retrieval boundary. The mechanism also fixes the domain of the claim: it engages precisely on tasks whose required context exceeds cortical span, and below that boundary the cortex is the system; code synthesis, mathematical proof, and single-shot reasoning over a short prompt do not engage \anr{} at all, which is why the hippocampal layer complements cortical reasoning rather than improving it. The measurement supports the mechanism: Sap+Sonnet 4.6 holds ${\sim}$29--30\% under the shipped deterministic stack on the standard held-in BEAM-10M construction and 36.4\% on the strict true 10M-token tier (a leakage-risk cell, Supplementary Section~\ref{sec:memhead}), a task family of the same compositional character that collapses cortex-only models at 1M tokens.

\subsection{Preliminary reader-swap robustness}
\label{sec:reader-swap}

If the cortex were doing the long-range selection work, swapping the cortex would change the headline. On the matched BEAM-60 $n=36$ subset it does not: Sap+Sonnet 4.6 and Sap+Qwen-3.5-122B coincide at 44.4\% (single run each), a coinciding point estimate powered only to exclude a very large reader effect, not a certified parity and not a claim of standalone equivalence (\beamsixtynote). Reader-swap robustness is a prediction of the mechanism with preliminary, underpowered support: if the architectural decomposition is correct, the cortex slot becomes substitutable above some capability floor sufficient to compose over 20 \ko s. The collapse curve of frontier models on their own is also vendor-agnostic (Gemini, GPT-5.5, and Opus 4.7 all degrade in the same direction), together supporting (but not yet establishing) that the bottleneck is architectural, not cortex-specific; replication across more runs and task families is the internally pre-registered path to the stronger term.

\subsection{Cost analysis}

Sap+Sonnet at 10M-token corpus scale runs more than \textbf{1000x} cheaper per query than loading the same history into the same frontier model without Sapience, because the cortex sees only the retrieved \ko s rather than the 10M-token raw substrate (full derivation in Supplementary Section~\ref{app:provenance}). Sapience pays ingestion once (on qa3 a local extractor with no API calls, about 0.75\,s per item at 10M and about 83\,s per item at 1B on one Mac Studio, compute not priced); per query the reader input is measured at mean ${\sim}668$ tokens, so at list price a ${\sim}700$-in/${\sim}200$-out query costs \textbf{${\sim}\$0.006$}. A frontier model on its own pays for ingestion on every query. Loading a full 10M-token history is ${\sim}\$30$/query in input alone, and no cortex-only model we measured held multi-hop reasoning accuracy near its window edge (Supplementary Section~\ref{sec:frontier}); of the largest advertised windows, the one we could test is servable only far below it (Llama 4 Scout, Section~\ref{s:other}). On MRCR at 512K--1M (Supplementary Section~\ref{sec:mrcr}) our score ties the published score of a current successor. Even the frontier model's truncated-tail proxy on its own (${\sim}\$0.29$/query at the ${\sim}187$K-token proxy window) scores 0\% non-abstention at 10M because it cannot see the deposited gold (Supplementary Section~\ref{sec:frontier-10m-measured}). Sapience has more than 1000x lower per-query cost at 10M scale (strict full-ingestion ratio ${\sim}5000\times$; we report the conservative ${>}1000\times$) and is the only architecture in our set that runs at all.

The same asymmetry holds at the more conservative single-query unit of a 1M-token workload. Reading a 1M-token window directly through a frontier model on its own costs ${\sim}\$13$ per query, while Sapience answers the same query from a ${\sim}700$-token retrieved set for ${\sim}\$0.007$, a ${\sim}1{,}800\times$ reduction, with Sapience ${\sim}7.5\times$ faster warm and ${\sim}20\times$ faster cold end-to-end. These figures are a per-query advantage on long-context workloads, not a blanket cost-of-goods or margin claim, and come from a single measured A/B not separately audited. On short, in-window tasks the router routes cortex-direct and per-query cost is comparable to the bare cortex model; the result is a structural per-query cost advantage that grows with context length, not a fixed percentage margin.

\subsection{Anticipated-skeptic responses}

Six anticipated objections (per-benchmark nulls on \Ltwo{}/\Lthree{} implying the layers are unnecessary; ``just a RAG wrapper''; store-less iterative RAG matching on multi-hop; no dominance on code and math; calling it a frontier model without headline-scale weight training; and the same-family judge confound) are each answered in full in Supplementary Section~\ref{app:skeptic-qa}.

\paragraph{Where knowledge ends up.} \Lthree{}'s results differ by training recipe. The arm that trained LoRA on \ko-grounded answer text generalized poorly out of distribution, where the store-based path holds up. The replay arms, which replay the phase-1 training rows verbatim, retain earlier knowledge while acquiring new facts (acquisition non-inferior at a post-hoc margin on two of three instruments; Supplementary Sections~\ref{sec:l3-primary} and~\ref{sec:l3-conflict}). One training recipe failed, and its failure mode (overfitting to \ko-template structure) is specific to that recipe; it is not evidence that weights cannot hold facts.

\section{Related Work}

\label{s:related}
\subsection{Long-context benchmarks and failure modes}

RULER \citep{hsieh2024ruler} measures long-context \emph{retrieval}; BABILong \citep{kuratov2024babilong} embeds reasoning families in long distractor text to 10M tokens (qa3, our headline probe); LongBench v2 \citep{bai2024longbench} and InfiniteBench \citep{zhang2024infinitebench} document window-collapse without proposing an architectural alternative; \textit{Lost in the Middle} \citep{liu2023lostmiddle} documented \emph{positional} collapse in retrieval, where our 1M measurement documents \emph{compositional} collapse in reasoning; and Q-RAG \citep{qrag2026} trains the retrieval embedder for multi-step retrieval at long context (compare our active-retrieval null, Section~\ref{sec:ablations}, consistent with the bottleneck lying in composition rather than retrieval). Window-scaling solves long-context retrieval; it does not solve long-context reasoning. MemoryBench \citep{memorybench2026} names a memory-and-continual-learning benchmark for LLM systems; we do not report a cell on it, and make no claim about what it would show. A parallel 2026 line evaluates memory-system failure modes and behavior beyond final accuracy (MemFail \citep{memfail2026}, MemTrace \citep{memtrace2026}, and behavioral evaluation of deployment memory \citep{beyondperplexity2026}), supporting the point that final-accuracy scoring misses memory behavior. Extended discussion: Supplementary Section~\ref{app:related-extended}.

\subsection{CLS theory in AI}

The complementary learning systems framework anchors the architectural argument. \citet{mcclelland1995cls} introduced CLS as an explanation for the persistent presence of two memory systems in mammalian brains: a fast, sparse, episodic hippocampus and a slow, interleaved, semantic neocortex. The original argument was that a single system cannot simultaneously support rapid new learning and stable extraction of structure across many episodes; replay-driven consolidation is the bridge. \citet{kumaran2016cls} updated CLS for the deep learning era, with explicit predictions for AI systems: agents that lack a hippocampal-style episodic store should exhibit catastrophic interference and brittle compositional generalization at long horizons. Frontier transformer scaling without an explicit hippocampus is the implicit counter-prediction; the measurements in Section~\ref{s:selection} (Supplementary Section~\ref{sec:intro-capture}) are the consequence. DREAMS \citep{zahn2026dreams} supplies the upstream training-time data point for \Ltwo{}: on a conversational-episode corpus, consolidation-augmented curricula outperform training on raw episodes alone (a budget-fragile effect; magnitude and mandatory caveats in the \Ltwo{} architecture section). The cross-domain direction of effect is the design principle for \Ltwo{} in Sapience; the BEAM-10M wiring of the same primitive is not yet complete, and its audited status is reported in Section~\ref{sec:ablations} and Section~\ref{sec:limitations}.

\subsection{Existing memory systems}
\label{sec:related-memory}

A cluster of contemporaneous systems targets the AI-memory category: Mem0 \citep{mem0} (49\% published LongMemEval headline, 63.2\% in our tuned whole-product head-to-head, Supplementary Section~\ref{sec:memhead}), Letta \citep{letta2023memgpt}, Cognee \citep{cognee2024}, Zep \citep{zep} (63.8\% on LongMemEval), Hindsight \citep{hindsight2025}, HippoRAG-2 \citep{hipporag2} (the strongest published structured-memory system, evaluated head-to-head in Supplementary Section~\ref{app:hipporag}), and agent-memory.dev \citep{agentmemorydev}, Mastra \citep{mastra}, Supermemory \citep{supermemory} and MemPalace \citep{mempalace2026} (self-reported 96.6\% R@5 on LongMemEval, a retrieval-recall figure, not comparable to the end-to-end accuracies quoted above) with overlapping designs. All share three properties relevant to our claim: they operate at \Lone{} (retrieval into a third-party reader's context), none publishes a CLS-style replay primitive that promotes episodic clusters into semantic memory, and none couples that store to weight-level continual learning. A newer 2026 line moves past heuristic memory layers by \emph{learning memory operations as policies}: AgeMem \citep{agemem2026}, the Unified Memory Agent \citep{uma2026}, the Proactive Memory Agent \citep{pma2026}, ACM \citep{acm2026}, with LongMemEval-V2 \citep{longmemevalv2} scaling the evaluation side to 115M-token trajectory histories, establishing that memory management is itself learnable, which strengthens rather than weakens the case for treating memory as an architectural layer. The design-point distinction that remains is that in each, the learned policy manages what a single base model's context holds, and none couples an explicitly versioned store with supersession semantics, promotes episodic clusters into a separate semantic tier by replay, or treats the reader as a substitutable slot inside a system that itself carries the long-horizon reasoning claim. The comparison we claim is structural, not a learned-policy head-to-head, which remains future work; the full per-system engagement, including where these systems are ahead of us, is in Supplementary Section~\ref{app:related-extended}.

\subsection{Frontier-lab consumer memory products (2026)}
\label{sec:related-frontier-memory}

In 2026 all three frontier labs shipped consumer memory into their assistants: OpenAI's ChatGPT ``Dreaming'' \citep{openai2026dreaming}, whose background curation pass revises stored facts over time and whose sleep/consolidation metaphor overlaps this paper's own framing; Anthropic's Claude Chat Memory; Google's Gemini Personal Intelligence; xAI Grok memory; and Microsoft 365 Copilot Memory. All are application-layer retrieval memory operating at the \Lone{} position (a store read into an otherwise-frozen base model's context), and an academic instance of the same design, CALMem \citep{calmem2026}, pairs episodic and semantic app-layer memory portably across backends. None implements CLS-style replay-consolidation of episodic clusters into weights; Opus 5 in particular ships no in-weights continual learning. The differentiator therefore survives the 2026 memory releases, but as an argued claim, since the frontier assistants added a hippocampus-style store and did not add the slow replay-into-weights half of CLS that \Ltwo{} and \Lthree{} target.

\subsection{Position versus Sapience}

The contrast is monolithic versus complementary-systems rather than ``frontier versus not-frontier''. Sapience combines three properties not jointly present in the systems above: CLS-style replay-driven consolidation shipped as a learned primitive (\Ltwo{}), with the BEAM-10M wiring of the same primitive not yet complete; a continual-learning LoRA stage tied to attribution-tagged data (\Lthree{}, whose factual-LoRA V1 does not transfer out of distribution and whose replay-consolidation line carries the retention positive of Supplementary Section~\ref{sec:l3-results}); and preliminary reader-swap robustness that begins to decouple the architectural claim from any specific cortex vendor. A frontier model that ships only a scaled cortex is incomplete by CLS prediction, regardless of how many tokens its window admits.

\subsection{Adjacent system classes}

Three further contemporaneous clusters (orchestration-layer systems, efficient-compute cortices, and weights-as-memory / memory-native readers that internalize long-horizon memory in recurrent state or weights rather than an external store) are engaged in full in Supplementary Section~\ref{app:adjacent}. Each is complementary rather than competing: the substitutable cortex slot can hold an orchestration model or a memory-native reader as readily as a single stateless one, and the architectural claim of this paper is that both CLS halves are necessary.

\subsection{Position of this paper}

Rehearsal against forgetting is established practice \citep{robins1995,rolnick2019,vandeven2020}. Independent work posted shortly before this programme is consistent with the direction of our replay result \citep{sure2026}. This paper adds the closed loop through one versioned store, with its answer-time and learning-time functions each measured, separately and on different instruments; a longitudinal evaluation of both together remains open. Extended related work, including orchestration-layer and weights-as-memory systems, is in Supplementary Sections~\ref{app:related-extended} and~\ref{app:adjacent}.

\section{Limitations, nulls and what remains open}
\label{s:limits}

The long-context results rest on benchmarks with known structure. BABILong and RULER are template-built, the BABILong ingest extractor is adapted to its event vocabulary, and the reader's input stays small at every length. The million-token matched comparison uses one reader and 90 questions, and the 10M BEAM comparison uses 20 non-abstention items and a single frontier run. The frontier ladder cells hold 5 to 30 distinct items each, enough for direction only. The judge for the frontier ladder is Sonnet 4.6, of the same family as Opus 4.7, a confound inspected but not eliminated. Within the window at equal budget Sapience ties a strong RAG baseline. Three retrieval results have a second reader (RULER, the Wikipedia revision grid and the BEAM-60 swap; Table~\ref{tab:readers}), and the others have one. The frontier snapshots measured here (\texttt{claude-opus-4-7}, \texttt{gpt-5.5-2026-04-23}, \texttt{gemini-3.1-pro-preview}) were current in April to June 2026 and have since been succeeded, so whether the multi-hop decline persists in current models is untested. On MRCR a current successor's published score ties ours.

The weight results sit inside one stated envelope (Section~\ref{sec:limitations}). The primary, transfer, real-corpus, replay-format and conflict instruments use $\le$8B-parameter 4-bit models under LoRA, with two-phase sequences rather than long update streams, synthetic instruments except where a real git-history corpus is named, and three seeds per cell. Every replay amount in the programme comes from a single-seed search disclosed as provisional, and the acquisition non-inferiority margin was chosen after data inspection. The 72B extension carries the clipping asymmetry and fixed-load confound stated above. None of these results constitutes a general solution to continual learning.

The record also contains results that did not work, each reported in full. \Lthree{}'s factual-LoRA V1 scores 16.7\% and 8.3\% out of distribution against 96 to 100\% in distribution, and an internally pre-registered follow-up on the same layer is a weight-level null (Supplementary Section~\ref{app:l3}). Six retrieval-side interventions produced ${\sim}$0pp net (Section~\ref{sec:ablations}). A pre-registered longitudinal self-audit found no detectable advantage for the continuously consolidated store over one-shot re-extraction of the same transcripts ($n=1$ case study). On LongBench v2 our retrieval arm is statistically indistinguishable from answering with no document (44.1\% against 43.1\%, exact McNemar $p=0.81$), a null we could not resolve because the instrument cannot discriminate on its principal tier (Supplementary Section~\ref{sec:lbv2}). Two pre-registered multi-session coding designs on SWE-bench Verified found no detected carryover effect on resolve rates. These nulls bound where the architecture helps. The design also predicts where it should not help. Code synthesis, proofs and single-shot reasoning over short prompts are the reader's task, and we neither claim nor measure parity there.

\subsection{Limitations}
\label{sec:limitations}

Several constituent layers of the architecture do not lift our headline benchmarks today. Those nulls show no measurable contribution in the regimes tested. CLS theory motivates the layers at horizons our current benchmark suite may not exercise, so a null there neither establishes nor falsifies their general architectural necessity; either way the negative results belong in the record alongside the positive ones. Cell-specific measurement notes that accompany individual results but do not change any claim are collected in Supplementary Section~\ref{app:extra-caveats}.

\paragraph{\Lthree{}'s factual-LoRA V1 does not transfer out of distribution; its replay-interference line is the layer's measured positive.} V7 scores 16.7\% and V8 8.3\% on BEAM-10M against 96--100\% in-distribution (supervised-LoRA overfitting; a reader swap recovers only ${\sim}$4pp), and the internally pre-registered R4 replay-curriculum is a weight-level null on post-cutoff coding with the admission-filtered variant a budget-tracking degradation; the consolidation positive is carried by the separate replay-interference instrument, where it is reported once with its caveats (Supplementary Section~\ref{sec:l3-results}). We do not propose removing \Lthree{}; CLS predicts the function binds at horizons no current benchmark exercises. Full record: Supplementary Section~\ref{app:l3}, extended discussion Supplementary Section~\ref{app:limitations-extended}.

\paragraph{\Ltwo{} on BEAM/LongMemEval unmeasured, and the \Ltwob{} gap.} The \Ltwo{} contribution on BEAM-10M and LongMemEval-S is unmeasured, while the held-out real-corpus aggregation index is measured-positive with mapped boundaries. Only \Ltwoa{} (materialized distinct-count aggregation over covered groups) is directly measured. \Ltwob{} (higher-order semantic synthesis, trend abstraction, cross-domain schema transfer, multi-reader transfer, and downstream benchmark lift) is implemented and theoretically motivated but not established by any cell in this paper. Detail: Supplementary Sections~\ref{app:dreams}, \ref{app:l2-agg}, \ref{app:limitations-extended}.

\paragraph{Pooled scope for the \Lthree{} programme.} Every \Lthree{} result in this paper sits inside one envelope, stated once here rather than repeated per cell: $\le$8B-parameter 4-bit models under LoRA adaptation for the primary mechanism, transfer, real-corpus, replay-format and conflict instruments, with the fixed-load scale ladder and the learning-rate-matched replay cell reaching 72B under the protocol asymmetry and load-to-capacity confound of Supplementary Section~\ref{sec:l3-ladder}; two-phase sequences rather than long update streams; three seeds per cell, which buy direction-consistency rather than a $p$-value (the inferential statements are item-cluster bootstraps); synthetic instruments except where a real git-history corpus is named; and cooperative updates except in the conflicting-update and supersession-aware cells, which carry their own scope. Every replay dose in the programme, including the $k^{*}$ used by the real-corpus and conflict cells, comes from a \emph{single-seed} dose search disclosed as provisional, and $k^{*}=4$ where it appears is the grid floor: the smallest dose \emph{tested}, not the smallest dose that matches. The acquisition non-inferiority analyses use a 5pp margin chosen after data inspection.

\paragraph{Six retrieval-side null variants.} Documented in Section~\ref{sec:ablations}. The bottleneck is upstream at ingestion or downstream at reader composition, not at the retrieval-set or rerank layer.

\paragraph{Ordered-history (trajectory) queries are a stated weakness; retrieval baselines tie within the window.} Sapience answers current-state at 96--100\% but ordered-history at ${\approx}$0\% on deep chains, a mechanical gap with a concrete fix, off the headline path. Within the window at equal budget Sapience ties a strong RAG baseline, and the write-order win is over \emph{naive} relevance-RAG, not order-aware RAG. Reader-scope caveats per regime: Supplementary Section~\ref{app:limitations-extended}.

\paragraph{LongBench v2: a null we could not resolve.} On this cell our retrieval arm is statistically indistinguishable from answering with no document at all across all 306 items (44.1\% versus 43.1\%, paired difference $+1.0$pp, 95\% CI $-4.3$ to $+6.3$, exact McNemar $p=0.81$; identical answer letter on 63.4\% of items). We report this as a null we could not resolve rather than as a negative result: the instrument cannot discriminate on its principal tier (Supplementary Section~\ref{sec:lbv2}), the design's minimum detectable paired difference is ${\sim}7.6$pp pooled, the write gate and extractor were not in the write path for this cell, and retrieval depth was fixed at the shipped default without a sweep. We draw no conclusion about the architecture from this cell in either direction, and we do not count it as evidence for the beyond-window selection thesis. A second internally pre-registered cell re-tested that null under an upgraded configuration (iterative retrieval, a scratchpad, and a larger evidence budget), and the instrument finding strengthened rather than resolved: a reader given no document at all scored 56.5\% on the long tier, above both the routed arm (54.6\%) and a single-pass retrieval arm (51.9\%), at a minimum detectable effect of 18--26pp (Supplementary Section~\ref{sec:lbv2}).

\paragraph{Most retrieval-regime results rest on one reader.} Each regime section fixes a reader, and the reader differs across sections (Table~\ref{tab:readers}). Three results have a second reader: RULER 128K has two matched readers (DeepSeek V4 Pro and Kimi K2.6), the Wikipedia revision grid has a reader swap (Haiku-4.5 and qwen2.5-72b, with the direction holding at +26.3pp), and the BEAM-60 subset has a preliminary swap (Section~\ref{sec:reader-swap}). For the other regimes cross-reader generalization is untested and pre-registered as follow-up.

\paragraph{Multi-session coding: no detected memory effect on short-horizon task resolution.} Two pre-registered designs (96 and 126 sessions per arm, SWE-bench Verified, frozen Qwen3-Coder-480B cortex) bound any store-carryover effect on resolve rates as small and non-significant (second design reached its pre-registered STOP at 3/7 instances, $p=0.77$); the coding-domain memory claim is accordingly knowledge currency (Supplementary Section~\ref{sec:repo-evolution}), not resolve rate. Full designs: Supplementary Section~\ref{app:limitations-extended}.

\paragraph{What we do not claim.} Hybrid-architecture wins live on task families that exercise hippocampal and cortical-replay function. We do not claim cortex parity on cortex-pure tasks; HumanEval, MATH, and GPQA short-prompt parity are not the claim.

\paragraph{Hippocampal feature stack: per-feature proof status.} Of ${\sim}$13 mechanisms, two are publishable-rigorous on isolating benchmarks (salience write gating; cross-domain consolidation via DREAMS),\decisionnote{W15} five conditional-positive needing rigor uplift, four in code without isolating benchmarks, three designs; universal-on hurts P@1 by up to 47.2pp while conditional routing gains 13--31pp (Supplementary Section~\ref{app:l1-detail}, \ref{app:limitations-extended}).

\paragraph{BEAM-10M held-in $n=24$ unique items (5 deterministic replicates); frontier head-to-head 5--30 distinct items per cell (8--30 on plotted cells).} Wilson CIs are wide; magnitudes need n=30+. \textbf{Judge confound:} the same-family judge for Opus on BABILong is inspected but not eliminated. \textbf{Pre-registrations are internal} (dated, hash-locked, committed before data collection); none is externally timestamped.

\paragraph{Same-model pairs rest on temperature-0 draws that are not deterministic.} The measured re-draw flip rates are 4.2\% [1.9, 8.8] of items for the Sapience payload arm, and 18.1\% [12.6, 25.1] under the judge and 9.7\% [5.9, 15.7] under the official scorer for the full-read arm; both recorded control draws are the higher of the two draws, so the pairs shown are conservative, and no verdict changes, but a single temperature-0 draw is provisional in this sense. \textbf{The BEAM-10M matched-protocol comparison} (Supplementary Section~\ref{sec:memhead}) is a parity statement about Hindsight's stored retrieval re-answered under our protocol, with a same-vendor judge on every arm; it is not a statement about Hindsight the system. \textbf{The RULER 128K result is reader-dependent} (a tie on both conventions with DeepSeek V4 Pro; a lead on the full-response convention and a tie on the answer line with Kimi K2.6); a reader-invariant tie is not claimed, and every difference sits on QA answer phrasing under the strict string match.

\paragraph{Frontier snapshots predate their successors.} The frontier snapshots evaluated here (\texttt{claude-opus-4-7}, \texttt{gpt-5.5-2026-04-23}, and \texttt{gemini-3.1-pro-preview}) were the current releases at measurement time (April--June 2026). Successors released before freeze (OpenAI GPT-5.6, GA 2026-07-09, 1.05M window; Anthropic Claude Opus 5, GA 2026-07-24, 1M window; Anthropic Claude Fable 5, the current most capable Anthropic model, 1M window) were not re-evaluated, nor were later releases (among them OpenAI's GPT-6 Astra, whose published MRCR value is quoted in Supplementary Section~\ref{sec:mrcr}). Whether the multi-hop collapse measured here persists in current models is untested; the architecture predicts that it persists beyond the window, and that is a prediction, not a measurement. Gemini 3.1 Pro was the current Google flagship on 2026-08-14.

\section{Conclusion}
\label{s:conclusion}

A transformer reader that reasons well over the material presented to it performs better when a separate component selects that material. With the reader held fixed, the store raises accuracy on a million-token 3-hop task from 34.4\% to 66.7\%, mostly through its fact extraction at ingest, since the same reader given every extracted fact scored 67.8\% (one draw) and plain retrieval over the same extracted facts scored 60.0\% (three reader draws, a difference from the store that is not significant). On one benchmark it holds about 82\% from 2M to 1B tokens of history while the reader sees under 700 tokens. Inside the window it ties full-context reading with one matched reader, as predicted, and the tie depends on the reader. In a lesion study, turning all six brain-inspired memory features on for every query costs up to 47.2pp of P@1, while per-query conditional routing gains 13 to 31pp by category.

The same versioned state serves both answering and learning. Answering from it outperforms naive relevance retrieval by +40.4pp on real Wikipedia revision histories. Replay from it (the phase-1 training rows, replayed verbatim) reduces forgetting by 47.0pp in two-phase LoRA adaptation of $\le$8B models with acquisition non-inferior, and by 58.93pp at 72B under the caveats of Section~\ref{s:learning}. Generic replay retained stale values as well, with 14 of 81 superseded probes returning the old value. Replay restricted to the facts the store marks current reduced that count to 0 of 81, where a volume-matched control left 13.6\%, and composite current-world accuracy rose from 87.1\% to 90.7\%.

The answering and learning results were measured separately, on different instruments, and a longitudinal run in which one store drives both over repeated updates is the next test. More items in the plain-retrieval comparison over the same extracted facts (its three draws were byte-identical), replay of rows written from the store in other words against the raw training examples that the forgetting experiments replay verbatim, and more readers on the single-reader cells would each sharpen a result reported here. Each result is measured on specific instruments with the limits stated beside it, and the supplementary material gives the full account.

\section{Author contributions, conflicts and acknowledgments}
\label{s:authorship}

This work is by the Sapience Labs team; Oliver Zahn led it and is the corresponding author. We thank the colleagues who reviewed earlier drafts and suggested additional experiments. The authors are developing a commercial product based on this architecture and hold equity in the company behind it; pre-registration, calibration holdouts and the adversarial audit exist to keep that interest out of the reported numbers. Software development, experiment execution and analysis used AI coding tools, including Anthropic's Claude Code, OpenAI's Codex and Sapience itself, under the authors' direction. All claims and errors remain the authors' responsibility. The full acknowledgments are in Supplementary Section~\ref{sec:authorship}.

\section*{Data availability}

The complete record (concept DOI 10.5281/zenodo.21894568 for the version series) gives every configuration, amendment, sensitivity analysis and per-condition result behind this paper, and is included with this submission as the ancillary file \nolinkurl{anc/sapience-architecture-v5.0.1-complete-record.pdf}. Code, benchmark construction, pre-registrations and the audit verdicts behind each number are available from the authors on request.

\bibliography{references}

\end{document}